\documentclass{article}

\usepackage{arxiv}

\usepackage[utf8]{inputenc} 
\usepackage[T1]{fontenc}    
\usepackage{hyperref}       
\usepackage{url}            
\usepackage{booktabs}       
\usepackage{multirow}
\usepackage{amsfonts}       
\usepackage{nicefrac}       
\usepackage{microtype}      
\usepackage{lipsum}		
\usepackage{graphicx}
\usepackage{natbib}
\usepackage{doi}

\usepackage{amsmath,amsfonts,bm}

\def\eqref#1{equation~\ref{#1}}

\def\1{\bm{1}}

\def\ra{{\textnormal{a}}}

\def\rl{{\textnormal{l}}}

\def\rx{{\textnormal{x}}}
\def\ry{{\textnormal{y}}}

\def\rva{{\mathbf{a}}}

\def\rvm{{\mathbf{m}}}

\def\rvs{{\mathbf{s}}}

\def\rvx{{\mathbf{x}}}
\def\rvy{{\mathbf{y}}}
\def\rvz{{\mathbf{z}}}

\def\rmX{{\mathbf{X}}}

\def\vzero{{\bm{0}}}

\def\vtheta{{\bm{\theta}}}
\def\va{{\bm{a}}}

\def\vs{{\bm{s}}}

\def\vv{{\bm{v}}}
\def\vw{{\bm{w}}}
\def\vx{{\bm{x}}}
\def\vy{{\bm{y}}}

\def\mG{{\bm{G}}}

\def\mI{{\bm{I}}}

\def\mU{{\bm{U}}}

\def\mX{{\bm{X}}}

\DeclareMathAlphabet{\mathsfit}{\encodingdefault}{\sfdefault}{m}{sl}
\SetMathAlphabet{\mathsfit}{bold}{\encodingdefault}{\sfdefault}{bx}{n}

\def\gD{{\mathcal{D}}}

\def\gH{{\mathcal{H}}}

\def\sP{{\mathbb{P}}}

\newcommand{\E}{\mathbb{E}}

\newcommand{\R}{\mathbb{R}}

\title{Multivariate Time Series Causal Foundation Model with In-Context Learning}

\date{} 					

\author{ Mehmet Yigit Balik \\
	Department of Computer Science\\
	Aalto University\\
	Espoo, Finland \\
	\texttt{mehmet.balik@aalto.fi} \\
	\And
	Pekka Marttinen  \\
	Department of Computer Science\\
	Aalto University\\
	Espoo, Finland \\
	\And
	Harri L{\"a}hdesm{\"a}ki  \\
	Department of Computer Science\\
	Aalto University\\
	Espoo, Finland \\
}

\newcommand{\modelabb}{MTS-CFM}

\newcommand*\diff{\mathop{}\!\mathrm{d}}

\renewcommand{\headeright}{}
\renewcommand{\shorttitle}{Multivariate Time Series Causal Foundation Model}

\hypersetup{
pdftitle={Multivariate Time Series Causal Foundation Model with In-Context Learning},
pdfsubject={stat.ML, cs.LG},
pdfauthor={Mehmet Yigit Balik, Pekka Marttinen, Harri L{\"a}hdesm{\"a}ki},
pdfkeywords={prior-data fitted networks, in-context learning, time series, causal inference, foundation models},
}

\begin{document}
\maketitle

\begin{abstract}
	Predicting how a dynamic system evolves under a sequence of interventions is central to healthcare, economics, and engineering, and is complicated by time-varying confounding when treatments depend on history. Classical methods are trained from scratch per dataset and predict a single scalar outcome. Prior-data fitted networks (PFNs) enable training-free inference, but temporal PFNs either lack interventions or predict only one target variable, ignoring how the other covariates respond to treatment. We introduce MTS-CFM, a multivariate time series causal foundation model that forecasts every variable of the system, both the outcome and all covariates, over a multi-step horizon under a planned treatment sequence. Given an individual's history, a context set of related trajectories, and the treatment plan, it predicts the entire horizon in one forward pass without fine-tuning. MTS-CFM is trained entirely on synthetic trajectories sampled from a prior over temporal structural causal models with explicit treatment assignment. Without task-specific training, it performs competitively with domain-trained baselines and a causal PFN on interventional outcome prediction, while forecasting time-varying covariates more accurately than comparable baselines. These results make in-context learning a practical route to causal forecasting under dynamic treatments.
\end{abstract}


\section{Introduction}
Decision-making is often sequential, whether a clinician alters medication based on evolving vitals or an engineer adjusts a system in response to sensor feedback. The central challenge in these settings is predicting a system's trajectory under a specific sequence of interventions. Estimating this from observational data is difficult due to time-varying confounding. Because current treatments are determined by historical covariates, which were themselves influenced by past treatments, covariates act both as confounders and as mediators, and naive adjustment becomes biased \citep{robins1986new, robins2000marginal}. Accounting for this complex structure is the core of interventional prediction.

Existing estimators for this problem span from classical marginal structural models \citep{robins2000marginal} to modern neural architectures utilizing recurrent networks \citep{lim2018forecasting, li2021g}, balanced representations \citep{bica2020estimating}, and transformers \citep{melnychuk2022causal, xiong2024g, hess2024g}. Despite this progress, these models must be trained from scratch for each new dataset, requiring substantial data, tuning, and computational resources. Furthermore, they in general restrict their predictions to a single scalar outcome. Real-world interventions, however, impact the entire system. A clinician, for instance, must monitor not just tumor size, but also blood counts and overall organ function, as these responses often determine the safety of a treatment.

Foundation models present a compelling alternative to training from scratch, leveraging in-context learning to rapidly adapt to unseen tasks \citep{bommasani2021opportunities, brown2020language}. Prior-data fitted networks (PFNs) formalize this paradigm: by training a transformer exclusively on synthetic data from a prior distribution, the model learns to approximate Bayesian posterior inference in one forward pass \citep{muller2022transformers}. While PFNs and similar architectures have demonstrated impressive capabilities in tabular classification \citep{hollmann2025accurate}, zero-shot time-series forecasting \citep{dooley2023forecastpfn, ansari2024chronos, das2024decoder, woo2024unified, taga2025timepfn, hoo2026from}, static causal inference \citep{balazadeh2026causalpfn, robertson2026pfn, ma2026foundation}, and even temporal contexts \citep{zare2026causal, thumm2026interventional}, a critical gap remains. Standard temporal foundation models lack a mechanism for interventions; static causal PFNs cannot handle sequential treatments, and an existing longitudinal causal PFN is constrained to predicting a single target variable per time step, neglecting how the broader system responds.

\begin{figure}[t]
\begin{center}
\includegraphics[width=\textwidth]{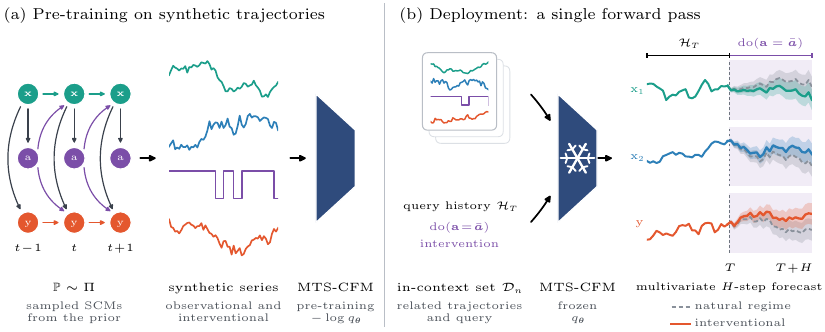}
\end{center}
\caption{Overview of \modelabb. (a) The model learns entirely from synthetic multivariate trajectories drawn from a temporal SCM prior. (b) Using an in-context set and query history, \modelabb\ instantly forecasts all variates of the system under a planned intervention in a single forward pass.}
\label{fig:main_fig}
\end{figure}

We introduce \modelabb\ (illustrated in Figure~\ref{fig:main_fig}), a multivariate time series causal foundation model that closes this gap. Given a unit's history (an individual trajectory, such as a single patient), a cohort of related trajectories, and a treatment plan specifying the intervention for the horizon, \modelabb\ predicts the future of the outcome and covariates in a single forward pass. It is trained entirely on synthetic data. On simulated benchmarks and a real-world dataset with time-varying covariates, it matches or improves upon domain-trained baselines and a longitudinal PFN on outcome prediction while also accurately forecasting all covariates in the system. Our contributions are as follows:
\begin{itemize}
    \item We formalize causal forecasting under time-varying treatments as amortized interventional multi-step inference for every variable, rather than for a single scalar target per time step.
    \item We propose \modelabb, a transformer that attends sequentially across time, variables, and trajectories, supporting varying numbers of variables, time steps, and units at linear cost.
    \item We show that a single pre-trained model matches or exceeds specialized baselines and a longitudinal causal PFN on outcome prediction in systems with time-varying covariates, and provides the most accurate covariate forecasts among the comparable methods.
\end{itemize}

\section{Related Work}

\paragraph{PFNs.} PFNs have emerged as a powerful paradigm for in-context learning. By pre-training on synthetic data drawn from a prior, PFNs perform inference on unseen tasks in a single forward pass without gradient updates. \citet{muller2022transformers} demonstrated that transformers can implicitly execute Bayesian inference when trained in this manner. Building on this foundation, \citet{hollmann2025accurate} introduced TabPFN, a tabular foundation model that solves classification and regression tasks in a fraction of a second while matching or exceeding traditional machine learning baselines.

\paragraph{Static causal PFNs.} The in-context learning capabilities of PFNs have recently been directed towards causal effect estimation. For static cross-sectional data, \citet{balazadeh2026causalpfn} introduced CausalPFN to perform amortized causal effect estimation, while \citet{robertson2026pfn} proposed Do-PFN to leverage in-context learning for accurate causal inference. \citet{ma2026foundation} established the broader viability of foundation models for causal inference, introducing a principled structural causal model (SCM) prior framework that spans a range of causal inference settings, including back-door, front-door, and instrumental variable adjustment. However, these methods are limited to static settings and cannot handle time-varying treatments or temporal dynamics.

\paragraph{Time series models.} Transformer architectures have significantly advanced time series forecasting. \citet{nie2023a} demonstrated that segmenting time series into patches improves forecasting performance by preserving local information. Subsequent architectures like Gateformer \citep{lan2025gateformer} further advanced multivariate forecasting by introducing temporal and variate-wise attention combined with gated representations. The PFN framework has also been adapted for the temporal domain. \citet{dooley2023forecastpfn} proposed ForecastPFN for synthetically trained zero-shot forecasting. \citet{taga2025timepfn} extended these capabilities with TimePFN to improve multivariate forecasting via synthetic data generation, while \citet{potapczynski2026time} developed time-aware PFNs to incorporate exogenous variables into zero-shot forecasting pipelines. Bridging tabular and temporal modalities, \citet{hoo2026from} extended TabPFN to time series forecasting. All of these forecast observational futures, with no mechanism to condition on an intervention.

\paragraph{Time series causal inference.} Estimating potential outcomes over time under dynamic treatment regimes began with Marginal Structural Models \citep{robins2000marginal}. To capture non-linear dynamics, \citet{lim2018forecasting} introduced Recurrent Marginal Structural Networks, and \citet{li2021g} proposed G-net, a recurrent approach to $g$-computation. \citet{bica2020estimating} later used adversarially balanced representations to adjust for time-varying confounding. Attention-based models followed, including the Causal Transformer \citep{melnychuk2022causal} and the G-Transformer \citep{xiong2024g, hess2024g}. Bridging the gap between temporal causal inference and in-context learning, \citet{zare2026causal} explored causal longitudinal PFNs for interventional prediction, while \citet{thumm2026interventional} studied interventional time series priors for causal PFNs. Both focus on a single target per step, whereas \modelabb\ forecasts every variate.

\section{Problem setup}

\subsection{Background on PFNs}
\paragraph{PFNs for Static Data.}

Consider a supervised learning task with data-generating process $\sP$ that belongs to some class of data-generating distributions $\mathcal{P}$. Rather than fitting a separate model to each observed dataset, PFNs treat the unknown $\sP$ itself as a random object: a prior $\Pi$ is placed over $\mathcal{P}$, and inference for $\sP(\ry \mid \rvx=\vx)$ is framed as Bayesian model averaging with respect to $\Pi$ \citep{muller2022transformers}. A task, one dataset paired with its unknown data-generating process, is drawn by first sampling $\sP \sim \Pi$ and then a context $\mathcal{D}_n = \{(\vx_m,y_m)\}_{m=1}^n \stackrel{\text{i.i.d.}}{\sim} \sP$, which updates the prior via Bayes' rule, $\Pi(\sP \mid \mathcal{D}_n) \propto \Pi(\mathcal{D}_n \mid \sP)\,\Pi(\sP)$. Predictions at a query point $\vx$ marginalize out $\sP$:
\begin{equation}
    \Pi(\ry \mid \mathcal{D}_n, \vx) = \int \sP(\ry \mid \vx)\, \Pi(\sP \mid \mathcal{D}_n)\, \diff \sP. \nonumber
\end{equation}
This integral is generally intractable, so PFNs instead \emph{amortize} it: a transformer $q_\vtheta(\ry \mid \mathcal{D}_n, \vx)$ is trained to map any context--query pair directly to an approximation of the posterior predictive, with attention aggregating information across the (order-invariant) context. The parameters $\vtheta$ are fit once on synthetic episodes sampled from the prior, after which the network applies to any dataset well represented by the prior in a single forward pass, with no gradient updates. Training minimizes
\begin{equation}
    \mathcal{L}(\vtheta) = \E_{\sP \sim \Pi}\, \E_{\mathcal{D}_n,\, (\vx, y) \sim \sP} \big[-\log q_\vtheta(y \mid \mathcal{D}_n, \vx)\big]. \nonumber
\end{equation}

\paragraph{Causal Inference for Static Data.}
An extension of the static setting introduces a treatment alongside covariates $\rvx$ and outcome $\ry$, so that the population is now $(\rvx,\ra,\ry)\sim\sP$. Rather than the observational conditional $\sP(\ry\mid \rvx=\vx,\ra=a)$, the target of inference is the \emph{conditional interventional distribution} (CID) $\sP(\ry\mid \rvx=\vx,\operatorname{do}(\ra=a))$, obtained by intervening on the treatment via Pearl's do-operator \citep{pearl2009causality}. Building on the PFN framework above, recent work amortizes this interventional query itself: a prior $\Pi$ is placed over SCMs rather than over $\sP$ directly, the context $\mathcal{D}_n = \{(\vx_m,a_m,y_m)\}_{m=1}^n$ is sampled from the induced observational distribution, the query outcome is sampled from the interventional distribution obtained by applying $\operatorname{do}(\ra=a)$ to the sampled SCM, and a transformer $q_\vtheta\big(\ry \mid \mathcal{D}_n, \vx, \operatorname{do}(\ra=a)\big)$ approximates the CID \citep{robertson2026pfn}.

\paragraph{Time series PFNs.}
Static PFNs treat $(\vx_m,y_m)$ as exchangeable draws from a fixed $\sP$, which ignores the sequential dependence of time series. Temporal PFNs instead place a prior $\Pi$ over stochastic processes, sampling whole time series rather than i.i.d.\ tuples. Given an observed series $\mX_{0{:}T} = (\vx_0,\dots,\vx_T)$, the goal is defined over a future horizon $H$ as
\begin{equation}
    \Pi(\rmX_{T{+}1{:}T{+}H} \mid \mX_{0{:}T}) = \int \sP(\rmX_{T{+}1{:}T{+}H} \mid \mX_{0{:}T})\, \Pi(\sP \mid \mX_{0{:}T})\, \diff \sP, \nonumber
\end{equation}
which a probabilistic temporal PFN $q_\vtheta(\rmX_{T{+}1{:}T{+}H}\mid \mX_{0{:}T})$ can approximate by minimizing the analogous objective $\E_{\sP\sim\Pi}\,\E_{\mX_{0{:}T{+}H}\sim\sP}\big[-\log q_\vtheta(\mX_{T{+}1{:}T{+}H}\mid \mX_{0{:}T})\big]$. Existing temporal PFNs differ in how they model this target: some produce point forecasts \citep{dooley2023forecastpfn, taga2025timepfn}, and some reuse tabular PFNs with time-derived features \citep{hoo2026from}.

\subsection{Problem Formulation}
\label{sec:mtscfm_setup}
The two settings above address orthogonal limitations: temporal PFNs forecast future values without interventions, while causal PFNs support interventional queries only for static data. We consider the setting that combines both. At each time $t$, we observe a covariate $\rvx_t$, treatment $\ra_t$, and outcome $\ry_t$, and treatments may depend on the evolving history, which induces time-varying confounding. We index time from zero, so a unit observed for $T+1$ steps has its last observation at index $T$. 

Rather than restricting attention to a single scalar outcome, we treat the observed system as inherently multivariate. At each $t$, the covariate $\rvx_t \in \R^{d_x}$ is itself vector-valued, describing the full evolving state of the system alongside the treatment $\ra_t$, while the outcome $\ry_t \in \R$ remains a scalar quantity of interest, so that every covariate, together with the outcome, is forecast under intervention, rather than the outcome alone. Formally, let $\rx_{m, i, t}$ denote the scalar variate $i$ of sample $m$ at time $t$. For brevity, we drop indices when the context is unambiguous, writing the vector $\rvx_t$ for the full covariate state at time $t$, or $\rx_i$ when isolating a specific scalar variate. Each sample additionally carries a vector of static covariates $\rvs \in \R^{d_s}$ which may affect both the treatment assignment and the dynamics and therefore is part of the conditioning set rather than of the forecast target. The treatment is categorical, $\ra_t \in \mathcal{A} = \{0, 1, \dots, n_a {-} 1\}$.

The prediction is informed by an in-context dataset $\mathcal{D}_n = \{\mathcal{T}_m\}_{m=1}^{n}$ of $n$ trajectories $\mathcal{T}_m = (\vs_{m}, \mX_{m,0:T_{m}}, \va_{m,0:T_{m}{-}1}, \vy_{m,0:T_{m}})$ drawn i.i.d.\ from $\sP$, whose lengths $T_{m}$ may differ from one another and from the query's. Given the query unit's static covariates $\vs$ and its own observed history $\mathcal{H}_T = (\vx_0, y_0, a_0, \dots, a_{T{-}1}, \vx_T, y_T)$, the in-context dataset $\mathcal{D}_n$, and a treatment plan $\bar{\va} = (\bar{a}_T, \dots, \bar{a}_{T{+}H{-}1}) \in \mathcal{A}^{H}$ applied over the window $T{:}T{+}H{-}1$ with horizon $H$, the interventional quantity of interest is the CID of the future system state and outcome over $T{+}1{:}T{+}H$ under the planned intervention $\operatorname{do}(\rva_{T{:}T{+}H{-}1} = \bar{\va})$, abbreviated $\operatorname{do}(\rva = \bar{\va})$,
\begin{equation}
    \begin{split}
        \Pi\big((\rmX, \rvy)_{T{+}1{:}T{+}H} \mid \vs, \mathcal{H}_T, \mathcal{D}_n,
        \operatorname{do}(\rva = \bar{\va})\big)
    &= \int \sP\big((\rmX, \rvy)_{T{+}1{:}T{+}H} \mid \vs, \mathcal{H}_T,
    \operatorname{do}(\rva = \bar{\va})\big)\, \\
    &\qquad \times \Pi(\sP \mid \vs, \mathcal{H}_T, \mathcal{D}_n)\, \diff \sP,
    \end{split}
    \label{eq:cid_target}
\end{equation}
where $\rmX_{T{+}1{:}T{+}H} \in \R^{H \times d_x}$ and $\rvy_{T{+}1{:}T{+}H} \in \R^{H}$ denote the covariate and outcome trajectories over the full forecast horizon. Note that the plan is indexed $T{:}T{+}H{-}1$ while the forecast target is indexed $T{+}1{:}T{+}H$. The treatment $\bar{a}_t$ is the one that drives the transition into the state at $t+1$, so the two windows are offset by one step and the plan contains no treatment beyond the last predicted state. MTS-CFM targets the per-variable, per-step marginals of Equation~(1), that is, the CID of each covariate $\rx_{i,T{+}h}$ and of the outcome $\ry_{T{+}h}$ at every horizon step. Since marginalising over the remaining variables commutes with the integral over $\sP$, each marginal is itself the posterior predictive of the corresponding interventional marginal. Amortizing these quantities requires a network
\begin{equation}
q_\vtheta\big(v_{T{+}h} \mid \rvs, \gH_T, \gD_n, \mathrm{do}(\rva = \bar{\va})\big), \qquad v \in \{\rx_{1}, \dots, \rx_{d_x}, \ry\},\; h = 1, \dots, H,
\label{eq:qtheta}
\end{equation}
trained on multivariate trajectories generated under an explicit treatment-assignment mechanism depending on both the static covariates and the evolving history, so that both observational and interventional regimes are represented in the prior.

\paragraph{Identifiability.} Equation~(\ref{eq:cid_target}) is a posterior predictive, not a point estimate, so the usual causal assumptions enter through the prior $\Pi$ rather than through an adjustment argument on the target dataset: the objective is well-posed as long as every $\sP$ meets the four conditions for the $g$-formula \citep{robins1986new}, which $\Pi$ satisfies by construction (Appendix~\ref{app:identifiability}). Sequential ignorability, the condition that treatments depend only on the history $\mathcal{H}_t$ and statics $\vs$, still allows time-varying confounding and latent traits that act on the future through the observed trajectory; it rules out only a hidden cause of both treatment and outcome. Nothing further is required of the target dataset. Yet, as for any PFN, the guarantee is inherited only when the dataset falls within the support of $\Pi$.

\section{Multivariate Time Series Causal Foundation Model}
\subsection{Architecture}\label{sec:architecture}
\paragraph{Token grid.} \modelabb\ structures each task as a three-dimensional token grid indexed by (sample, time, variate). The sample dimension contains the $n$ in-context trajectories alongside the target query sample, while the time dimension covers the interval $0{:}T{+}H$ and any longer in-context trajectory. The variate dimension concatenates the outcome and the $d_x$ covariates, treating them as channels that share one input projection and one predictive head. Each cell in this grid is projected to $\R^{d_{\text{model}}}$ via a shared linear transformation. Distinct identity of each variate is instead provided by an additive learned embedding (Appendix~\ref{app:tokenization}). 

Treatments are one-hot encoded, linearly projected to $\R^{d_{\text{model}}}$, and added as an additional channel along the variate axis. This treatment sequence is temporally shifted such that the slice at time $t$ contains $\ra_{t-1}$, reflecting the treatment that induced the transition to the state $(\rvx_t, \ry_t)$. Each token is subsequently augmented with two additional features: a learned unit-type indicator to distinguish in-context trajectories from the query, and an MLP-derived embedding of the unit's static covariates $\vs$. For time steps beyond $T$, the unobserved query cells are populated with a learned mask token.

\begin{figure}[t]
\begin{center}
\includegraphics[width=\textwidth]{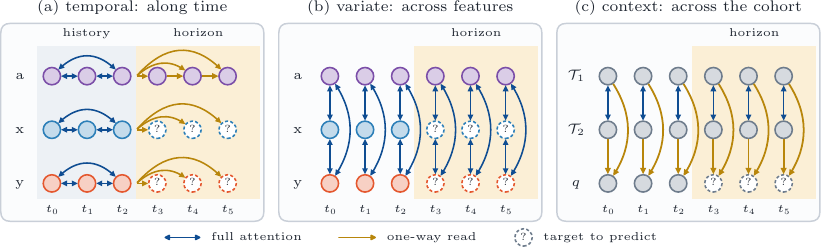}
\end{center}
\caption{Each layer applies three axis-wise attentions in sequence: (a)~temporal, within a variate over time, where targets read the history but are never read back; (b)~variate, full across treatment, covariates and outcome at one step; (c)~context, a one-way read from the cohort to the query. Context attention comes last, once the query has absorbed its history and variate--treatment interactions.}
\label{fig:attn_overview}
\end{figure}

\paragraph{Transformer layer.} Each of the $L$ layers applies three attention operations along a single axis of the grid, the other two folded into batch (Figure~\ref{fig:attn_overview}): \emph{temporal} attention over time at fixed sample and variate, which learns each channel's dynamics and carries rotary positional embeddings (RoPE) \citep{su2024roformer}; \emph{variate} attention over the $2 + d_x$ rows at fixed sample and time, which learns channel interactions and couples the treatment into the state; and \emph{context} attention over the $n+1$ units at fixed time and variate, the in-context learning axis as in TabPFN \citep{hollmann2025accurate}. Pairing cells at a common time index takes the cohort to share a clock origin, such as treatment initiation or admission. Each is a pre-norm residual block, and a pre-norm feed-forward block closes the layer.

Analogous to axial attention \citep{ho2019axial}, the sequential composition of the three sub-blocks ensures that any pair of cells can exchange information within a single layer, subject to the masks. Beginning with the second layer, each attention operation processes representations that have already been fused across the other two dimensions. Thus, the three mechanisms are deeply coupled rather than operating in parallel. Specifically, temporal attention processes a sequence where each time step already encapsulates the variate system and the broader cohort. Similarly, context attention compares units based on states that fully integrate observed trajectories and applied treatments. This encoding is precisely what enables the cohort to provide information about a counterfactual rather than simply the observational distribution. As a result, deeper layers successfully capture the complex interactions between all three factors, achieving this at a computational cost that scales with the sum rather than the product of the axis lengths. Placing context attention last ensures the query interrogates the cohort only after absorbing its own history, characteristics, and treatment plan.

\paragraph{Masking.} An observation mask hides unobserved cells, padded variates, and padded units from all three attention operations, which lets the model handle varying $d_x$, $T_m$, and $n$. The query's horizon cells are treated differently: they hold a learned mask embedding and exchange information with the other variates at the same time step, including the planned treatment, but are never read by cells at other time steps, so no unknown future state serves as temporal context. Otherwise, temporal attention is bidirectional over observed data: in-context units read their entire trajectories, and the query reads its full history, though its history tokens never read the plan. Within the horizon, only the treatment row is observed, since the plan $\bar{\va}$ is known, and it is read causally, so the treatment token at $T{+}h$ summarizes the observed treatment history and the planned treatments up to $\bar{a}_{T+h-1}$, but no later one; the masked state cells read the history alone. The prediction at $T{+}h$ thus never sees a later treatment, and all $H$ steps are predicted in one forward pass without feeding predictions back across time, though horizon cells still interact within a time step through variate attention. In context attention, the query reads all trajectories in $\mathcal{D}_n$, whereas in-context units read only one another, so no information from the query leaks into the cohort. The full masks for all units, including the in-context trajectories, are shown per axis in Figures~\ref{fig:attn_temporal}, \ref{fig:attn_variate}, and~\ref{fig:attn_context}, with further details in Appendix~\ref{app:mask_details}.

\paragraph{Prediction head and objective.} After the final layer, the query's horizon tokens are extracted, and the treatment channel is discarded. A shared predictive head then projects each remaining token into a univariate Gaussian mixture model with $K$ components, giving one predictive distribution $q_\vtheta\big(\ry_{T{+}h} \mid \cdot\big)$ and $q_\vtheta\big(\rx_{i,T{+}h} \mid \cdot\big)$ for every step and covariate, where $\cdot$ denotes the conditioning set of Equation~(\ref{eq:qtheta}). Each mixture approximates the corresponding per-variable, per-step marginal of the CID. Together, they parameterise these marginals. Within the horizon, the treatment row is read causally, so the token at step $T{+}h$ carries the history together with the preceding planned treatments, and variate attention then injects this summary into every target variate at that step. Every marginal is therefore predicted from the full multivariate history, cohort and plan, but given these inputs the head represents no dependence between predicted variables or horizon steps. The training objective minimizes the negative log-likelihood (NLL) of this mixture over all valid cells, plus two regularization terms: a Huber loss applied to the mixture mean, and a hinge penalty on the maximum mixture weight. The Huber loss is introduced because NLL alone can be reduced by widening the predictive distribution rather than improving its mean, which can degrade the point estimates used during evaluation. Meanwhile, the hinge penalty prevents the distribution from collapsing into a single Gaussian mode \citep{zare2026causal}. More details are provided in Appendix~\ref{app:head_loss}.

\subsection{Training}\label{sec:training}

\paragraph{Prior.} \modelabb\ is trained exclusively on synthetic data from the temporal SCM prior of \citet{zare2026causal}, whose explicit treatment-assignment mechanism provides the interventional targets required by our objective. We summarize it here and give full details in Appendix~\ref{app:prior}. Each task draws a fresh $\sP \sim \Pi$, used for one gradient update and then discarded. The generator first samples the dimensionality $d_x \sim \mathcal{U}\{1,\dots,10\}$ and maximum lag $K \in \{1,2\}$, then a sparse acyclic graph for instantaneous relationships and lagged dependencies whose density decays geometrically with lag. Each variable receives its own noise profile, a simple non-linear function, and a persistence term, giving a mix of deterministic, stochastic, smooth, and non-smooth dynamics. For a random subset of covariates, this mechanism is replaced by one of five motifs: leaky action memory, saturating accumulation, homeostatic reversion, error-driven feedback, or a smoothed readout of another variable. These motifs mimic regulated, bounded, or delayed responses and are the only pathways through which interventions alter the covariate state. The outcome is a separate autoregressive process that tracks either a single variate or a hidden affine projection of the entire state, with its own noise, a weak trend, and both direct and accumulated treatment effects. A per-unit latent confounder $\rvz \sim \mathcal{N}(\vzero, \mI_3)$ drives both the initial state and the treatment policy; in 30\% of tasks the model also observes static covariates $\rvs$, noisy and partially discretized proxies for $\rvz$. Treatments follow a stochastic behavior policy driven by the current state, treatment history, and $\rvz$. Because the policy reacts to states altered by earlier treatments, the trajectories exhibit time-varying confounding.

\paragraph{Datasets and targets.} Each training dataset contains a cohort of $n \sim \mathcal{U}\{3,\dots,200\}$ samples alongside a single query sample from the same task. All samples are simulated forward under the behavior policy, the query until a random cutoff time $T \sim \mathcal{U}\{1,\dots,60\}$ and each in-context sample until its own, separately sampled length. An intervention plan $\bar{\va}$ is generated for the future window $T{:}T{+}H{-}1$, and the query sample is re-simulated under this new plan, keeping its latent confounder $\rvz$, mechanisms, and $\mathcal{H}_T$ fixed. The supervised target is thus a draw from $\sP\big((\rmX,\rvy)_{T{+}1{:}T{+}H} \mid \vs, \mathcal{H}_T, \operatorname{do}(\rva = \bar{\va})\big)$, covering every variable over the horizon rather than only the outcome at one time step. To prevent information leakage, inputs and labels are normalized using statistics computed from the cohort, never incorporating the query's future data. 

\paragraph{Optimization.} Because episodes are generated on the fly, the model never encounters the same data twice, removing the need for a training and validation split over the prior. A single optimization step processes $B = 256$ newly sampled tasks, divided into 64 micro-batches for gradient accumulation. Since peak activation memory depends only on the micro-batch size, accumulation allows large cohorts and long time axes without exceeding memory limits. Each micro-batch contributes to the gradient in proportion to its weighted number of supervised cells, $\sum_c w_c$ in Equation~(\ref{eq:loss}) in Appendix~\ref{app:head_loss}, to avoid mean-of-means averaging across episodes with different $d_x$. Training runs for $10{,}000$ steps, totaling 2.56 million unique synthetic episodes. We use the AdamW \citep{loshchilov2018decoupled} optimizer with a linear learning rate warmup and subsequent cosine decay. We use global-norm gradient clipping and the selective activation checkpointing described in Appendix~\ref{app:memory}. All hyperparameters are in Tables~\ref{tab:hparams_arch} and~\ref{tab:hparams_opt}, and the prior's sampling ranges are in Appendix~\ref{app:prior}.

\section{Experiments}
\subsection{Setup}\label{sec:setup} 
To assess our approach, we use four domains: cancer tumor growth \citep{geng2017prediction}, HIV treatment dynamics \citep{adams2004dynamic}, pharmacokinetic/pharmacodynamic (PK/PD) models of warfarin \citep{holford1986clinical,international2009estimation,hamberg2010pharmacometric}, and intensive care records from MIMIC-III \citep{PhysioNet-mimiciii-1.4, pollard_physionet_2026, wang2020mimic}. Full technical details for these environments are available in Appendix~\ref{app:benchmarks}. Since the cancer, warfarin, and HIV domains are driven by synthetic, partially mechanistic models, they support interventional forward simulations. We can therefore compute exact interventional values by replaying a patient's dynamics under any treatment sequence. By contrast, MIMIC-III consists entirely of retrospective, real-world patient logs. Hence, we use it only to assess factual predictions under the care that was administered. We follow the evaluation protocol used in \citet{zare2026causal}, casting all domains into a common time-series format, where patient histories are capped at 60 steps and a horizon of $H=5$. For each domain, a task fixes a confounding level $\gamma$ (ten levels), a context size ($n \in \{40, 80, 160, 320, 500\}$) and one of two repetitions with different random seeds, giving $10 \times 5 \times 2 = 100$ tasks. In the simulated domains, $\gamma$ controls the strength of time-varying confounding. In MIMIC-III, confounding cannot be varied, so its tasks instead differ in which patients are randomly drawn as context and query. A query asks for a patient's future under one treatment plan from one forecast origin $T$. Every time step from $T = 10$ onward serves as an origin, and each query uses only the observed history up to that point. At each origin, the simulators provide one-step queries under all four treatments and horizon-5 queries under ten plans sampled from $\mathcal{A}^{H}$, whereas MIMIC-III provides a single factual query of each kind. Appendix~\ref{app:benchmarks} gives the number of queries per domain and task.

\paragraph{Baselines.}
We compare \modelabb\ with seven baselines: six dataset-specific estimators for longitudinal treatment effects, covering the main methodological families, and one longitudinal causal PFN. The marginal structural model (MSM) \citep{robins2000marginal} and Recurrent Marginal Structural Networks (RMSN) \citep{lim2018forecasting} correct for time-varying confounding through inverse-probability weighting. G-Net \citep{li2021g} performs $g$-computation with recurrent networks. Counterfactual Recurrent Networks (CRN) \citep{bica2020estimating} learn treatment-invariant representations through adversarial balancing. The Causal Transformer (CT) \citep{melnychuk2022causal} and G-Transformer (GT) \citep{hess2024g} use attention-based sequence models. These six select hyperparameters on a validation split of the context trajectories, then fit final weights on the full context set before the queries are scored. The seventh baseline, CausalLongPFN (CLPFN) \citep{zare2026causal}, is, like \modelabb, pre-trained only on synthetic data and receives the context trajectories as context input, with no gradient updates at test time. Unlike \modelabb, it predicts a single target variable at a time.

\paragraph{Prediction protocol.}
Every method sees the same information for each query: the static covariates $\vs$, the unit's history $\mathcal{H}_T$ up to the forecast origin $T$, the context set $\mathcal{D}_n$, and the planned treatments $\bar{\va} = (\bar{a}_T, \dots, \bar{a}_{T{+}H{-}1})$. The first planned treatment $\bar{a}_T$ produces the state at $T{+}1$, and a prediction at step $T{+}h$ may use only $\bar{a}_T, \dots, \bar{a}_{T{+}h{-}1}$. We report one-step ($h = 1$) and horizon-5 ($h = H = 5$) performance. In the cancer, warfarin, and HIV simulators, the plan is an intervention, and the ground truth is obtained by running simulator forward from the unit's state at $T$ under that plan. In MIMIC-III, the plan is the plan actually administered, and the ground truth is the observed future. \modelabb\ returns all $H$ steps in one forward pass, and its point forecast is the mean of its predictive distribution.

\paragraph{Covariate forecasting.}
Most longitudinal estimators forecast only the outcome, so the covariate forecasts of \modelabb\ can be compared against only a few methods. G-Net predicts covariates natively: its $g$-computation rollout forecasts every covariate at each future step. CLPFN, in contrast, forecasts one target column and cannot predict multivariate targets. We therefore query it once per covariate, labelling covariate $j$ as the target variable and the original outcome as one of the remaining variates, which leaves the conditioning set unchanged and only alters which variable is forecast (Appendix~\ref{app:baseline_covariates}). This needs $d_x$ separate runs per task, each predicting a single covariate, whereas \modelabb\ forecasts all covariates and the outcome in a single pass. Covariate accuracy is computed per variable on the normalized scale and averaged over the $d_x$ covariates of a domain. Because the cancer benchmark has no covariates, this comparison covers HIV, warfarin, and MIMIC-III only.

\paragraph{Metrics.}
We report root mean square error (RMSE) on a normalized scale. Normalization statistics are computed from the context trajectories alone. For each task, we pool the errors of all scored queries, average the task-level values within a domain, and report the standard deviation. Because both PFNs output predictive distributions, we also compare their probabilistic quality. The metrics are NLL, the continuous ranked probability score (CRPS), calibration error of the probability integral transform (PIT-ECE), and the coverage and width of central 80\% and 90\% prediction intervals.

\subsection{Results}
\label{sec:results}

\begin{table}[t]
\centering
\scriptsize
\setlength{\tabcolsep}{2.8pt}
\newcommand{\ms}[2]{#1{\scriptsize$\pm$#2}}
\caption{Outcome prediction results. Normalized RMSE, lower is better. \textbf{Bold}, \underline{underline} and \textit{italic} mark the best, second-best and third-best result per column.}
\label{tab:main_results}
\vspace{0.2mm}
\resizebox{\linewidth}{!}{
\begin{tabular}{lcccccccc}
\toprule
& \multicolumn{2}{c}{Cancer ($d_x = 0$)} & \multicolumn{2}{c}{HIV ($d_x = 5$)} & \multicolumn{2}{c}{MIMIC-III ($d_x = 9$)} & \multicolumn{2}{c}{Warfarin ($d_x = 9$)} \\
\cmidrule(lr){2-3} \cmidrule(lr){4-5} \cmidrule(lr){6-7} \cmidrule(lr){8-9}
Model & One-step & Horizon-5 & One-step & Horizon-5 & One-step & Horizon-5 & One-step & Horizon-5 \\
\midrule
\modelabb\
& \textbf{\ms{0.169}{0.227}} & \ms{0.343}{0.301}
& \textbf{\ms{0.042}{0.015}} & \textbf{\ms{0.173}{0.098}}
& \textbf{\ms{0.592}{0.246}} & \textbf{\ms{0.677}{0.320}}
& \underline{\ms{0.028}{0.008}} & \underline{\ms{0.161}{0.070}} \\
CLPFN
& \textit{\ms{0.173}{0.267}} & \ms{0.365}{0.412}
& \textit{\ms{0.060}{0.028}} & \ms{0.261}{0.132}
& \underline{\ms{0.604}{0.255}} & \textit{\ms{0.697}{0.300}}
& \textit{\ms{0.036}{0.024}} & \textit{\ms{0.204}{0.151}} \\
MSM
& \ms{0.201}{0.287} & \ms{0.465}{0.434}
& \ms{0.061}{0.028} & \ms{0.248}{0.121}
& \ms{0.606}{0.240} & \ms{0.813}{0.360}
& \textbf{\ms{0.014}{0.007}} & \textbf{\ms{0.152}{0.076}} \\
RMSN
& \textit{\ms{0.173}{0.265}} & \textbf{\ms{0.249}{0.312}}
& \underline{\ms{0.053}{0.029}} & \underline{\ms{0.189}{0.116}}
& \textit{\ms{0.605}{0.244}} & \ms{0.712}{0.309}
& \ms{0.049}{0.042} & \ms{0.227}{0.201} \\
G-Net
& \underline{\ms{0.172}{0.245}} & \textit{\ms{0.311}{0.249}}
& \ms{0.084}{0.060} & \textit{\ms{0.237}{0.152}}
& \ms{0.613}{0.251} & \ms{0.714}{0.330}
& \ms{0.085}{0.079} & \ms{0.256}{0.252} \\
CRN
& \ms{0.236}{0.271} & \underline{\ms{0.269}{0.314}}
& \ms{0.210}{0.133} & \ms{0.372}{0.198}
& \ms{0.616}{0.249} & \ms{0.727}{0.289}
& \ms{0.281}{0.280} & \ms{0.502}{0.297} \\
CT
& \ms{0.221}{0.285} & \ms{0.879}{0.622}
& \ms{0.099}{0.067} & \ms{0.880}{0.576}
& \ms{0.618}{0.248} & \ms{0.935}{0.352}
& \ms{0.085}{0.086} & \ms{0.794}{0.627} \\
GT
& \ms{0.217}{0.281} & \ms{0.372}{0.456}
& \ms{0.094}{0.056} & \ms{0.342}{0.193}
& \ms{0.620}{0.251} & \underline{\ms{0.694}{0.196}}
& \ms{0.158}{0.188} & \ms{0.546}{0.646} \\
\bottomrule
\end{tabular}
}
\end{table}

\paragraph{Outcome prediction.} Without any gradient updates, \modelabb\ is competitive with estimators retrained on every task (Table~\ref{tab:main_results}). It is best at both horizons on HIV, where it reduces the horizon-5 RMSE of CLPFN by 33\%, and on MIMIC-III. On warfarin, it improves on CLPFN at both horizons and is second to MSM. Warfarin's INR-based dosing and near-linear one-step dynamics suit the MSM, whose margin fades by horizon-5. Cancer is an outlier for our setting with no time-varying covariate; variate attention has nothing to exploit and \modelabb\ reduces to an outcome-only forecaster. It is still the most accurate at one step.

\paragraph{Covariate prediction.} \modelabb\ has the lowest covariate error in four of six settings, ties CLPFN on one-step warfarin (Table~\ref{tab:covar_results}), and loses only on one-step MIMIC-III. Its advantage grows with the horizon, with reductions of 33\% (HIV), 15\% (warfarin), and 2\% (MIMIC-III) relative to CLPFN at horizon-5. It is best on 19 of 23 covariates at horizon-5 (Tables~\ref{tab:covar_hiv}--\ref{tab:covar_warfarin} in Appendix~\ref{app:additional_results}). Single-target models are competitive for one-step regression, but multi-step forecasts benefit from conditioning each variable's prediction on a representation shared across all variables and the plan, which \modelabb\ computes in one pass instead of $d_x$. G-Net's autoregressive rollout feeds its own predictions back as inputs, so errors compound across steps.

\begin{table}[t]
\centering
\scriptsize
\setlength{\tabcolsep}{2.8pt}
\newcommand{\ms}[2]{#1{\scriptsize$\pm$#2}}
\caption{Covariate prediction results. Normalized RMSE averaged over covariates, lower is better. Per-covariate results provided in Tables~\ref{tab:covar_hiv}-\ref{tab:covar_warfarin} (Appendix~\ref{app:additional_results}).}
\label{tab:covar_results}
\vspace{0.2mm}
\resizebox{\linewidth}{!}{
\begin{tabular}{lcccccc}
\toprule
& \multicolumn{2}{c}{HIV ($d_x = 5$)} & \multicolumn{2}{c}{MIMIC-III ($d_x = 9$)} & \multicolumn{2}{c}{Warfarin ($d_x = 9$)} \\
\cmidrule(lr){2-3} \cmidrule(lr){4-5} \cmidrule(lr){6-7}
Model & One-step & Horizon-5 & One-step & Horizon-5 & One-step & Horizon-5 \\
\midrule
\modelabb\
& \textbf{\ms{0.033}{0.020}} & \textbf{\ms{0.160}{0.083}}
& \ms{0.361}{0.224} & \textbf{\ms{0.446}{0.211}}
& \ms{0.028}{0.037} & \textbf{\ms{0.096}{0.131}} \\
CLPFN
& \ms{0.054}{0.031} & \ms{0.241}{0.089}
& \textbf{\ms{0.347}{0.218}} & \ms{0.454}{0.206}
& \textbf{\ms{0.023}{0.021}} & \ms{0.113}{0.118} \\
G-Net
& \ms{0.097}{0.020} & \ms{0.224}{0.048}
& \ms{0.404}{0.182} & \ms{0.506}{0.187}
& \ms{0.088}{0.037} & \ms{0.192}{0.113} \\
\bottomrule
\end{tabular}
}
\end{table}

\paragraph{Calibration.} Table~\ref{tab:pfn_onestep_calibration} compares the one-step predictive distributions of the two PFNs for the outcome, with \modelabb\ scored on the same scalar marginal as CLPFN. \modelabb\ has lower NLL on all four domains and lower CRPS on all but cancer, where the two tie. It cuts CLPFN's PIT-ECE by more than a third on HIV and by half on MIMIC-III. Its HIV intervals are about a third narrower at nearly the same coverage, and its MIMIC-III intervals are slightly wider and slightly closer to nominal coverage. On warfarin it is more accurate and sharper but has a higher PIT-ECE. On cancer the models are close except on NLL, though CLPFN reaches slightly higher coverage with narrower intervals. Both models fall below nominal coverage on cancer and HIV and stay within three points of it on MIMIC-III and warfarin. At horizon 5 (Table~\ref{tab:pfn_horizon5_calibration}), \modelabb\ is better on every metric, while CLPFN's intervals stay narrow and cover only 18--48\% of outcomes at the 80\% level.

\begin{table*}[t]
\centering
\caption{One-step probabilistic prediction quality of the two PFNs, scored on the outcome variable only. Coverage is better the closer it is to its nominal level.}
\label{tab:pfn_onestep_calibration}
\vspace{0.2mm}
\resizebox{\linewidth}{!}{
\begin{tabular}{llrrrrrrrr}
\toprule
Domain & Model & RMSE $\downarrow$ & NLL $\downarrow$ & CRPS $\downarrow$ & PIT-ECE $\downarrow$ & Cov.\ 80\% & Width 80\% & Cov.\ 90\% & Width 90\% \\
\midrule
\multirow{2}{*}{Cancer}
  & \modelabb\  & 0.169 & -0.685 & 0.087 & 0.042 & 66.6\% & 0.167 & 74.9\% & 0.219 \\
  & CLPFN & 0.173 & -0.590 & 0.087 & 0.027 & 71.0\% & 0.114 & 77.9\% & 0.151 \\
\cmidrule(lr){1-10}
\multirow{2}{*}{HIV}
  & \modelabb\  & 0.042 & -1.716 & 0.024 & 0.021 & 73.2\% & 0.090 & 83.8\% & 0.117 \\
  & CLPFN & 0.060 & -1.387 & 0.035 & 0.041 & 69.4\% & 0.122 & 80.7\% & 0.163 \\
\cmidrule(lr){1-10}
\multirow{2}{*}{MIMIC-III}
  & \modelabb\  & 0.592 & 0.860 & 0.323 & 0.010 & 82.2\% & 1.400 & 90.2\% & 1.842 \\
  & CLPFN & 0.604 & 0.903 & 0.326 & 0.012 & 77.5\% & 1.239 & 87.1\% & 1.662 \\
\cmidrule(lr){1-10}
\multirow{2}{*}{Warfarin}
  & \modelabb\  & 0.028 & -2.095 & 0.019 & 0.033 & 79.9\% & 0.079 & 88.0\% & 0.104 \\
  & CLPFN & 0.036 & -2.023 & 0.020 & 0.032 & 82.1\% & 0.090 & 89.5\% & 0.121 \\
\bottomrule
\end{tabular}
}
\end{table*}

\begin{table*}[t]
\centering
\caption{Horizon-5 probabilistic prediction quality of the two PFNs, scored on the outcome variable only. Coverage is better the closer it is to its nominal level.}
\label{tab:pfn_horizon5_calibration}
\vspace{0.2mm}
\resizebox{\linewidth}{!}{
\begin{tabular}{llrrrrrrrr}
\toprule
Domain & Model & RMSE $\downarrow$ & NLL $\downarrow$ & CRPS $\downarrow$ & PIT-ECE $\downarrow$ & Cov.\ 80\% & Width 80\% & Cov.\ 90\% & Width 90\% \\
\midrule
\multirow{2}{*}{Cancer}
  & \modelabb\  & 0.343 & 0.415 & 0.218 & 0.065 & 51.6\% & 0.462 & 62.5\% & 0.606 \\
  & CLPFN & 0.365 & 3.737 & 0.250 & 0.106 & 27.1\% & 0.128 & 34.2\% & 0.168 \\
\cmidrule(lr){1-10}
\multirow{2}{*}{HIV}
  & \modelabb\  & 0.173 & -0.070 & 0.111 & 0.052 & 56.6\% & 0.270 & 70.3\% & 0.359 \\
  & CLPFN & 0.261 & 3.839 & 0.199 & 0.124 & 18.2\% & 0.124 & 24.4\% & 0.167 \\
\cmidrule(lr){1-10}
\multirow{2}{*}{MIMIC-III}
  & \modelabb\  & 0.677 & 1.027 & 0.381 & 0.012 & 82.9\% & 1.700 & 90.9\% & 2.227 \\
  & CLPFN & 0.697 & 1.619 & 0.421 & 0.064 & 48.2\% & 0.833 & 63.5\% & 1.188 \\
\cmidrule(lr){1-10}
\multirow{2}{*}{Warfarin}
  & \modelabb\  & 0.161 & -0.591 & 0.098 & 0.035 & 76.2\% & 0.332 & 84.1\% & 0.461 \\
  & CLPFN & 0.204 & 2.596 & 0.147 & 0.101 & 29.6\% & 0.077 & 36.7\% & 0.103 \\
\bottomrule
\end{tabular}
}
\end{table*}

\section{Conclusion}
We introduced \modelabb, a multivariate time series causal foundation model that predicts the CID of the outcome and every covariate at each step of the horizon. \modelabb\ is trained only on synthetic trajectories from a prior over temporal SCMs, and it answers a new query in a single forward pass by attending in turn across time, variables, and in-context trajectories. On benchmarks with time-varying covariates, the same pre-trained model matches or improves upon baselines trained from scratch on each dataset. Our model also gives the most accurate covariate forecasts in settings we evaluated, and yields better-calibrated predictive distributions on most domains. These findings indicate that in-context learning over a sufficiently rich causal prior is a practical route to training-free forecasting of how the outcome and covariates of a system respond to treatment, which is closer to what sequential decision-making in medicine and other fields actually requires.

\paragraph{Limitations and future work.} \modelabb\ is only as reliable as the match between its prior and the target data. Larger systems, continuous doses, and time-varying unobserved confounding lie outside the prior, and the model does not flag such queries. On covariate-free systems such as cancer, it offers no structural advantage. The cohort is indexed on a common clock, so units with staggered entry or irregular sampling must first be aligned to a shared origin. Interventional performance is evaluated on simulations only. Finally, the head predicts marginal mixtures, so it cannot sample coherent joint trajectories. Future work includes broader priors and joint predictive distributions.
\bibliographystyle{unsrtnat}
\bibliography{references} 

\clearpage
\appendix

\section{Architecture Details}
\label{app:architecture} 
Throughout this appendix, $B$ denotes the number of tasks per gradient step (Section~\ref{sec:training}), and $B_{\mu}$ the number of tasks per micro-batch, i.e., in one forward pass; $n$, $d_x$, $d_s$, $n_a$, $T$, and $H$ retain their definitions from Section~\ref{sec:mtscfm_setup}. Because time sequences are zero-indexed, the unified padded temporal dimension is defined with length $T_{\text{ax}} = \max\big(T + H,\, \max_m T_{m}\big) + 1$. All units within a task share this single time axis, which must be sufficiently long to span both the query's prediction horizon and the maximum duration of any in-context trajectory. Consequently, $T_{\text{ax}}$ will exceed $T + H + 1$ whenever a context trajectory satisfies $T_{m} > T + H$. For any individual unit, temporal positions extending beyond its last time step are padded and masked out as keys during attention. Finally, we write $V = 2 + d_x$ for the width of a task's variate axis (treatment row, outcome, covariates). Tasks in a micro-batch may differ in $n$, $d_x$, and $T_{\text{ax}}$, so each axis is zero-padded to its maximum over the micro-batch, and padded units and variates are masked in the same way as padded time steps. Whenever $n$, $T_{\text{ax}}$, and $V$ describe a batched tensor below, they denote these maxima, e.g., $V = 2 + \max d_x \le 2 + d_x^{\max}$. The initial pre-layer input tensor therefore has shape $(B_{\mu},\, n{+}1,\, T_{\text{ax}},\, V,\, d_{\text{model}})$ for every forward pass through the network.

\subsection{Tokenization}\label{app:tokenization}
The scalar values of both outcome and covariate cells are projected into the latent space via a shared linear transformation $\R \to \R^{d_{\text{model}}}$. Notably, the architecture relies on no variate-specific parameters. Instead, the specific identity of each variate is conveyed exclusively through an additive feature embedding. This embedding is indexed over the fixed set $\{0, 1, \dots, d_x^{\max}{+}1\}$, sized to the largest supported system ($d_x^{\max} = 10$, Table~\ref{tab:hparams_arch}), where index $0$ designates the treatment channel, index $1$ corresponds to the outcome, and indices $2, \dots, d_x{+}1$ are allocated to a task's $d_x$ covariates. This design choice lets a single parameterization handle tasks of varying dimensionality up to capacity.

Treatments are represented via a one-hot encoding over the treatment space $\mathcal{A}$. The resulting $n_a$-dimensional indicator vector is linearly mapped to $\R^{d_{\text{model}}}$ and subsequently shifted forward in time by one step, such that the treatment $\ra_{t-1}$ aligns with the temporal slice $t$. Because no intervention precedes the initial observation, the zeroth slice is populated with category $0 \in \mathcal{A}$ prior to encoding. Although this maps the initial step to a valid treatment level rather than a distinct missing token, we operate under the convention that level $0$ corresponds to a reference level.

Furthermore, static covariates $\vs$ are processed through a two-layer MLP ($\R^{d_s} \to \R^{d_{\text{model}}} \to \R^{d_{\text{model}}}$) equipped with GELU activations. The resulting static representation is broadcast across the temporal and variate dimensions of its respective unit, functioning as a uniform per-unit bias applied to every token. This approach avoids cluttering the attention mechanism with an arbitrary sequence of static tokens and keeps the model applicable when statics are absent, in which case $\vs$ is set to $\vzero \in \R^{d_s}$.

The additive embeddings (comprising feature, unit-type, and static terms) are applied uniformly to all tokens across every unit. Two distinct masking mechanisms then operate on this grid. The first hides unobserved content while keeping the token in place; the second removes a token from the attention computation altogether. The first applies to the query's prediction horizon. The unobserved scalars at $t > T$ are zeroed at the input, and their scalar-projection term is replaced by a single learned mask token, shared across all variates and horizon time steps. The additive terms are left untouched, so the cell retains its variate identity through the feature embedding. Its temporal coordinate is likewise preserved: RoPE is injected inside the temporal attention block, applied to queries and keys after projection, so position is supplied by the attention operation itself and does not depend on the content of the embedding. A masked horizon cell therefore sits at a known variate and a known time step while carrying no information about the value to be predicted. The second applies to every unit. Positions beyond a unit's last time step, $T_{m}$ for an in-context unit and $T{+}H$ for the query, are zero-padded and excluded as keys, so they contribute nothing to the output.

\subsection{Attention axes and cost}
 
Each attention reshapes the grid so that the attended axis is the sequence axis and the remaining axes are folded into the batch:
 
\begin{itemize}
    \item Temporal: $\big(B_{\mu}(n{+}1)V,\; T_{\text{ax}},\; d_{\text{model}}\big)$.
    \item Variate: $\big(B_{\mu}(n{+}1)T_{\text{ax}},\; V,\; d_{\text{model}}\big)$.
    \item Context: $\big(B_{\mu}T_{\text{ax}}V,\; n{+}1,\; d_{\text{model}}\big)$.
\end{itemize}
By factoring out the total token count $B_\text{eff} = B_{\mu}(n{+}1)T_{\text{ax}}V$ of a micro-batch, the computational complexity of a single layer evaluates to $O\!\big(B_\text{eff}\, d_{\text{model}} (T_{\text{ax}} + V + n + 1)\big)$ for the attention operations and $O\!\big(B_\text{eff}\, d_{\text{model}}^2\big)$ for the linear projections and feed-forward networks. Crucially, this demonstrates that the computational cost grows linearly with the total number of tokens and scales with the sum of the three dimension lengths, circumventing the prohibitively expensive quadratic scaling (driven by the product of these lengths) that would result from flattening the grid into a single joint attention operation. For efficient execution, the attention mechanisms across all three axes are implemented using PyTorch's \citep{paszke2019pytorch} fused scaled dot-product attention. Furthermore, RoPE is applied exclusively along the temporal dimension. No positional signal is injected into the other two dimensions: the variate axis carries no positional encoding, and variate identity comes only from the index-based feature embedding. The unit axis strictly omits positional encodings to guarantee that the model remains permutation-equivariant with respect to the context.

\subsection{Mask Details} \label{app:mask_details}

\begin{figure}[t]
\begin{center}
\includegraphics[width=\textwidth]{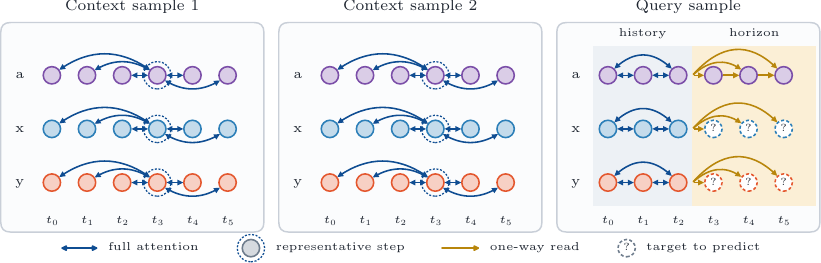}
\end{center}
\caption{Temporal attention. Context units read their trajectories bidirectionally. In the horizon, the target cells read only the history. The treatment row, the only one observed there, is read causally.}
\label{fig:attn_temporal}
\end{figure}

\paragraph{Temporal.} The temporal mask is what makes \modelabb\ a direct multi-step predictor: the query's horizon states are targets rather than keys on this axis, so the entire horizon is produced in one forward pass from the observed history and the treatment plan, with no autoregressive feedback. During temporal attention, in-context units process their entire trajectories bidirectionally, as they function strictly as encoders and do not contribute to the training loss. Likewise, the query reads its observed history $0{:}T$ bidirectionally in every row. Inside the horizon, its target cells read that history alone and never another horizon token, including those at earlier horizon steps, while the treatment row, the only row observed there, reads causally along the plan (Figure~\ref{fig:attn_temporal}). Because in-context tokens are able to aggregate information from their complete sequences, the subsequent same-$t$ context attention mechanism can supply the query with future evidence derived from the cohort. Crucially, this transfers valuable counterfactual signals without ever violating the temporal causal cutoff of the query's own pathway.

Furthermore, because temporal attention operates independently within each variate channel, a masked target position in the horizon never directly reads the treatment row. Instead, the treatment row carries the plan forward on its own: since slice $t$ encodes $\bar{a}_{t-1}$, the causal mask lets the treatment token at slice $T{+}h$ read the observed treatment history and the planned treatments $\bar{a}_T, \dots, \bar{a}_{T+h-1}$, but no later one, and variate attention at the same slice then injects this summary into the query cells. This enforces correct physical dependencies by isolating the predicted state to rely exclusively on the sequence of treatments logically upstream of it. These dual masking regimes are explicitly visible within the treatment row (Figure~\ref{fig:attn_temporal}, right panel), demonstrating bidirectional reading over the observed history side-by-side with causal reading across the prediction horizon.

\begin{figure}[t]
\begin{center}
\includegraphics[width=\textwidth]{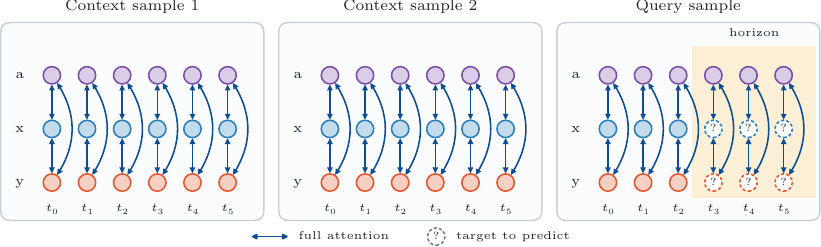}
\end{center}
\caption{Variate attention. All channels attend freely within a time slice, so the horizon's mask tokens read the planned treatment. This is the route by which interventions enter the forecast.}
\label{fig:attn_variate}
\end{figure}

\paragraph{Variate.} Along the variate dimension, no structural masking is imposed. Within any given time slice, all covariates, outcome and treatment freely attend to one another (Figure~\ref{fig:attn_variate}). The sole exceptions are the inactive, padded variate positions that exceed the task-specific dimensionality $d_x$. This fully connected structure applies equally to the query's prediction horizon: the learned mask tokens representing the unobserved outcome and covariates attend both to each other and to the provided future treatment. Consequently, this attention mechanism serves as the primary pathway through which planned interventions are integrated into the predicted future states.

\begin{figure}[t]
\begin{center}
\includegraphics[width=\textwidth]{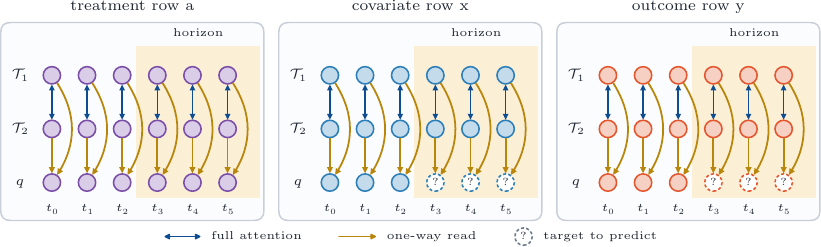}
\end{center}
\caption{Context attention. The cohort is fully connected internally; the query reads it but never the reverse, keeping the prediction permutation-invariant and the cohort cacheable.}
\label{fig:attn_context}
\end{figure}

\paragraph{Context.} This dimension adopts the context--query separation introduced by the PFN architecture \citep{muller2022transformers}, though in our design it is applied at the granularity of individual (time, variate) cells rather than globally per unit. Let $i$ denote the query row and $j$ the key column along the unit axis, where the first $n$ columns correspond to the in-context trajectories and the final column represents the target query. The structural attention mask is defined as $\mathbf{1}[\,j < n\,] \vee \mathbf{1}[\,i = j\,]$. To handle missing data and variable sequence lengths, this logical mask is intersected with the per-cell observation mask. The self key $i = j$ is exempt from this intersection and always retained, so every cell has at least one valid key, including a query horizon cell at a time slice where no in-context unit is observed. Ultimately, this allows the in-context cohort to be fully connected internally, while the query attends to the cohort in a strictly unidirectional manner (Figure~\ref{fig:attn_context}). This one-way information flow operates at every time index and across all variate rows, extending into the prediction horizon.

Within the context cohort, information is exchanged bidirectionally, yielding increasingly abstracted representations at greater network depths. Hence, an in-context token assimilates its unit's complete temporal trajectory alongside the broader population's dynamics at that specific coordinate. Consequently, in deeper layers, the query attends to a highly refined, high-level synthesis of the underlying process rather than raw input features. Furthermore, because the strictly unidirectional attention from the query to the cohort is maintained across every layer, the cohort's internal representation remains exclusively a function of $\mathcal{D}_n$. No information from the query is ever allowed to perturb the context embedding. This strict architectural isolation guarantees that the predictive distribution $q_\vtheta$ is permutation-invariant with respect to the context set, ensuring the output perfectly matches that of a single-query forward pass. Computationally, this design also allows the cohort's representations to be evaluated once and efficiently cached for reuse across multiple queries.

\subsection{Prediction Head and Loss}
\label{app:head_loss}
The head is evaluated only on the gathered query horizon tokens, of shape $(B_{\mu},\, H,\, V{-}1)$, where padded covariate channels are excluded from the loss. Throughout this section, $c$ denotes a valid horizon cell, that is, one (step, channel) pair of the query's outcome or covariates at a time $T{+}h$, and $z_c$ denotes its target value.

\paragraph{Mixture density.} For each cell, the head maps the token to the parameters of a $K$-component univariate Gaussian mixture,
\begin{equation}\label{eq:mixture}
    q_\vtheta(z_c) = \sum_{k=1}^{K} \pi_{c,k}\, \mathcal{N}\big(z_c \mid\, \mu_{c,k},\, \sigma_{c,k}^2\big),
\end{equation}
where the weights $\pi_{c,k}$ are obtained by a softmax over the mixture logits, the component means $\mu_{c,k}$ are bounded by a scaled $\tanh$, and the scales $\sigma_{c,k}$ are constrained to $[\sigma_{\min}, \sigma_{\max}]$ (Table~\ref{tab:hparams_arch}). The predictive mean and variance of the cell follow in closed form,
\begin{equation}\label{eq:mixture_moments}
    \hat{z}_c = \sum_{k} \pi_{c,k}\, \mu_{c,k},
    \qquad
    \hat{v}_c = \sum_{k} \pi_{c,k}\big(\sigma_{c,k}^2 + \mu_{c,k}^2\big) - \hat{z}_c^{\,2}.
\end{equation}
Point predictions used in evaluation are the mean $\hat{z}_c$.

\paragraph{NLL.} The primary term is the NLL of the target under the mixture,
\begin{equation}\label{eq:loss_nll}
    \ell_{\text{NLL}}(c) = -\log q_\vtheta(z_c).
\end{equation}
As a strictly proper scoring rule, it trains the full predictive distribution of each cell, so that $q_\vtheta$ approximates the per-variable, per-step marginal of the CID (Section~\ref{sec:architecture}).

\paragraph{Huber mean.} The Huber loss is introduced because NLL alone can be reduced by widening the predictive distribution rather than improving its mean, which can degrade the point estimates used during evaluation. We therefore add a robust regression loss on the mixture mean. With residual $r_c = \hat{z}_c - z_c$,
\begin{equation}\label{eq:loss_huber}
    \ell_{\text{mean}}(c) = 
    \begin{cases}
        \tfrac{1}{2}\, r_c^2, & |r_c| \le \delta,\\[2pt]
        \delta\big(|r_c| - \tfrac{1}{2}\delta\big), & |r_c| > \delta.
    \end{cases}
\end{equation}
This loss is quadratic for small residuals and linear for large ones, so its gradient stays bounded for large residuals. It is preferred over the squared error for this reason, as it stabilizes training.

\paragraph{Concentration.} To prevent the mixture from collapsing into a single Gaussian mode, we penalize the largest mixture weight when it exceeds a threshold $\tau$,
\begin{equation}\label{eq:loss_conc}
    \ell_{\text{conc}}(c) = \max\!\Big(0,\; \max_{k} \pi_{c,k} - \tau\Big).
\end{equation}
The term is zero whenever no component holds more than a fraction $\tau$ of the mass, so it leaves unimodal predictions possible but stops a single component from absorbing all \citep{zare2026causal}.

\paragraph{Cell weights.} Each cell receives a weight $w_c$, with $w_c = 1$ on the covariate channels and $w_c = w_{\ry} \ge 1$ on the outcome channel. When $w_{\ry} = 1$, the outcome and covariates contribute equally; when $w_{\ry} > 1$, the outcome contributes more to the loss, and the model prioritizes predicting it accurately. We set $w_{\ry} = d_x$ (Table~\ref{tab:hparams_opt}), so at each horizon step the outcome carries as much total weight as all covariates combined, independently of the task's dimensionality.
 
\paragraph{Objective.} Combining the three per-cell terms with weights $\lambda_{\text{mean}}$ and $\lambda_{\text{conc}}$, and normalizing by the total cell weight, gives
\begin{equation}\label{eq:loss}
    \mathcal{L}(\vtheta) = \frac{1}{\sum_c w_c}\sum_{c} w_c \Big[
    \ell_{\text{NLL}}(c)
    + \lambda_{\text{mean}}\,\ell_{\text{mean}}(c)
    + \lambda_{\text{conc}}\,\ell_{\text{conc}}(c) \Big].
\end{equation}
The normalizer $\sum_c w_c$ is the weighted number of supervised cells of a micro-batch, which is also the weight with which each micro-batch enters the accumulated gradient (Section~\ref{sec:training}).

\subsection{Memory}
\label{app:memory}
Because the tensor grid is instantiated across five dimensions and each layer executes three distinct attention mechanisms, activation memory, emerges as the primary hardware constraint. To mitigate this, we apply selective activation checkpointing \citep{chen2016training, korthikanti2023reducing} across every layer within the network. Crucially, this selection is performed at the granularity of individual operations rather than entire layers. Specifically, we preserve the intermediate outputs of computationally intensive operations, namely matrix multiplications and fused scaled dot-product attention kernels. Conversely, all lightweight operations, including normalizations, non-linear activations, tensor reshapes, masking, and residual additions, are discarded from memory and subsequently recomputed during the backward pass. This strategic retention optimally balances the memory-compute trade-off: by discarding only those states that are inexpensive to regenerate, we incur a minimal computational overhead. This efficiency strictly liberates sufficient memory to accommodate larger cohort sizes $n$ and sequence lengths $T_{\text{ax}}$ under a fixed hardware budget.

\subsection{Hyperparameters}
Tables~\ref{tab:hparams_arch} and~\ref{tab:hparams_opt} list the hyperparameters of the single pretrained model used for all experiments. Table~\ref{tab:hparams_arch} covers the architecture: the backbone, the task dimensions that set the size of the token grid, and the parameterization of the mixture head (Appendix~\ref{app:head_loss}). Table~\ref{tab:hparams_opt} gives the weights of the loss terms in Equation~(\ref{eq:loss}) together with the optimization schedule. The same model is applied to every benchmark without fine-tuning.

The resulting model contains 8 million trainable parameters. We have utilized a single A100 GPU with 80 GB of memory for training.

\begin{table}[t]
\centering
\small
\caption{Architecture hyperparameters.}
\label{tab:hparams_arch}
\vspace{0.2cm}
\begin{tabular}{llc}
\toprule
Symbol & Description & Value \\
\midrule
\multicolumn{3}{l}{\emph{Backbone}} \\
$d_{\text{model}}$ & Token embedding width & 256 \\
$d_{\text{ff}}$ & Feed-forward hidden width & 1024 \\
$L$ & Layers (each: three attentions + FFN) & 6 \\
$n_{\text{heads}}$ & Attention heads, all three axes & 8 \\
 & FFN activation & GELU \\
 & Normalisation & pre-norm LayerNorm \\
 & RoPE base frequency (temporal axis only) & $10^4$ \\
\midrule
\multicolumn{3}{l}{\emph{Task dimensions}} \\
$T_{\max}$ & Maximum time-axis length $T_{\text{ax}}$ (RoPE cache) & 66 \\
$H$ & Forecast horizon & 5 \\
$d_x^{\max}$ & Maximum number of covariates & 10 \\
$n_a$ & Treatment categories $|\mathcal{A}|$ (one-hot) & 4 \\
$d_s$ & Static covariate dimension & 5 \\
$n$ & In-context units per task (training) & $[3, 200]$ \\
$n_{\max}$ & Maximum in-context units per task (evaluation) & $500$ \\
\midrule
\multicolumn{3}{l}{\emph{Predictive head}} \\
$K$ & Mixture components per cell & 5 \\
 & Mixture-logit temperature & 1.0 \\
 & Mean bound ($\tanh$ scale) & 7.0 \\
$\sigma_{\min}$ & Scale floor & 0.02 \\
$\sigma_{\max}$ & Scale ceiling & 2.0 \\
\bottomrule
\end{tabular}
\end{table}

\begin{table}[t]
\centering
\small
\caption{Objective and optimization hyperparameters.}
\label{tab:hparams_opt}
\vspace{0.2cm}
\begin{tabular}{llc}
\toprule
Symbol & Description & Value \\
\midrule
\multicolumn{3}{l}{\emph{Objective}} \\
$\lambda_{\text{mean}}$ & Weight on the Huber mean term & 1.0 \\
$\delta$ & Huber transition point & 3.0 \\
$\tau$ & Concentration hinge threshold on $\max_k \pi_k$ & 0.9 \\
$\lambda_{\text{conc}}$ & Weight on the concentration hinge & 0.1 \\
$w_{\ry}$ & Outcome channel weight & $d_x$ \\
\midrule
\multicolumn{3}{l}{\emph{Optimization}} \\
 & Optimizer & AdamW \\
 & Peak learning rate & $0.005$ \\
 & Warmup & Linear \\
 & Schedule & Cosine \\
 & Weight decay & $0.01$ \\
 & Gradient clipping & $10$ \\
$B$ & Tasks per gradient step & $256$ \\
$B_{\mu}$ & Tasks per micro-batch & $4$ \\
 & Gradient accumulation steps & $64$ \\
 & Training steps & $10{,}000$ \\
 & Warmup steps & $500$\\
\bottomrule
\end{tabular}
\end{table}

\section{Pre-training Prior}
\label{app:prior}
In this section, we outline the data-generating prior based on \citet{zare2026causal}, the procedure for assembling a single training episode, and the optimization process. Our mathematical notation aligns with Section~\ref{sec:mtscfm_setup}: $d_x$ represents a task's total number of covariates, $\rvx_t \in \R^{d_x}$ denotes the covariate state, $\ry_t$ is the outcome, and $\ra_t \in \mathcal{A}$ indicates the applied treatment. Additionally, $\rvs$ stands for the static covariates, while $H$ defines the time horizon. Within a single unit, we drop the sample index, and the $i$-th variate of $\rvx_t$ is denoted by $\rx_{i, t}$, and we use $b(\ra) = (\ra \bmod 2, \lfloor \ra/2 \rfloor)$ to express the two-bit binary encoding of a treatment.

\subsection{Sampling}
A single task corresponds to a sampled temporal SCM, denoted as $\sP \sim \Pi$, which is generated through the following process.

\paragraph{Graph.} We first sample the system width $d_x \sim \mathcal{U}\{1,\dots,10\}$ and the maximum lag $K \sim \mathcal{U}\{1,2\}$. To guarantee an acyclic structure along the variate axes, the instantaneous (within-slice) adjacency matrix $\mG^{(0)}$ is formulated as a strictly lower-triangular Erd\H{o}s--R\'enyi graph. Its edge probability is defined as $p = 0.1 + 0.5\beta$, where $\beta \sim \mathrm{Beta}(2,2)$. For the temporal dependencies, the lagged adjacency matrices $\mG^{(k)}$ (for $k = 1,\dots,K$) are modeled as dense Bernoulli matrices. Their edge probabilities decay with distance as $p\,\gamma_\text{lag}^{k}$, where $\gamma_\text{lag} \sim \mathcal{U}(0.4, 0.8)$, ensuring that older states exert less influence. Finally, edge weights are drawn from zero-mean Gaussian distributions on this sampled support: $W^{(0)}_{ij} \sim \tilde{W}^{(0)}_{ij}\,G^{(0)}_{ij}$ for contemporaneous edges and $W^{(k)}_{ij} \sim \tilde{W}^{(k)}_{ij}\, G^{(k)}_{ij}$ for lagged edges, where $\tilde{W}^{(0)}_{ij} \sim \mathcal{N}(0, \sigma_w^2)$ and $\tilde{W}^{(k)}_{ij} \sim \mathcal{N}(0, (0.7\sigma_w)^2) $ with the base standard deviation drawn as $\sigma_w \sim \mathcal{U}(0.3, 1.0)$.

\paragraph{Generic mechanism.} A variate not claimed by a motif evolves as a sparse nonlinear autoregression,
\begin{equation}
    \rx_{i,t} \;=\; \alpha_i\, \rx_{i,t-1}
    \;+\; \phi_i\!\Big( \sum_{j<i} W^{(0)}_{ij}\, \rx_{j,t}
    \;+\; \sum_{k=1}^{K} \sum_{j} W^{(k)}_{ij}\, \rx_{j,t-k} \Big)
    \;+\; \epsilon_{i,t},
\end{equation}

where the within-slice summation incorporates the current slice as it is being constructed, whereas the lagged and persistence terms draw from a buffer that is delayed by one time step. The nonlinear function $\phi_i$ is selected uniformly from $\{\mathrm{id}, \tanh, \sin, \cos, \vert{}\cdot\vert{}, (\cdot)^2, \mathrm{ReLU}, \mathrm{softplus}\}$. The persistence parameter is either set to $\alpha_i = 0$ with a probability of $0.5$, or sampled from $\alpha_i \sim \mathcal{U}(0.5, 1.0)$. For the noise, each variate independently selects a distribution family from {Gaussian, uniform, Laplace}. The scale of this noise is $0$ half the time, meaning roughly 50\% of the covariates are deterministic given their parents, and otherwise it is computed as the task-level baseline $\sigma_0$ scaled by a factor sampled from $\mathcal{U}(0.5, 1.25)$. The task-level baseline scale $\sigma_0$ is drawn from $\mathcal{U}(0, 0.05)$ with probability $0.6$, and from $\mathcal{U}(0.05, 0.20)$ otherwise. To ensure the recursion remains bounded, states are clipped into the range $[-10, 10]$ during generation. Finally, to introduce a minority of non-stationary tasks, there is a $0.12$ probability that a task samples a second mechanism on the identical graph support. This new mechanism, complete with fresh weights and nonlinearities, takes effect at a random switch point located in the first two-thirds of the sequence.

\paragraph{Dynamical motifs.} Rather than using the generic mechanism, some covariates chosen via random permutation might be controlled by one of five structured channels (Table~\ref{tab:motifs}). These motifs serve two main purposes. First, they embed qualitative behaviors typical of real-world systems (such as accumulation with decay, bounded saturation, set-point regulation, closed-loop control, and slow proxy measurements) into the prior. Second, they provide the sole pathway for the treatment to influence the covariate state. The generic mechanism lacks a treatment term, whereas four of the five motifs respond to treatment directly, through the current treatment or the decaying treatment memory; the readout motif carries treatment effects only indirectly, by tracking another covariate.

\begin{table}[t]
\centering
\small
\caption{Dynamical motifs. Each claims a distinct covariate $i$ with the listed probability and replaces the generic mechanism there. $\rvm_{t}$ is the decaying two-bit treatment memory of the behaviour policy; $\rl_t \ge 0$ is a signal derived from it by multiplying a random factor drawn from $\mathcal{N}(0, 0.45^2)$, $j(i)$ a source covariate, and $\epsilon_{i,t}$ the covariate's own noise, omitted from the column for brevity. The saturating channel's baseline flow additionally carries a bounded modulation by the feedback covariate when the task has one.}
\label{tab:motifs}
\vspace{0.2mm}
\resizebox{\linewidth}{!}{
\begin{tabular}{llll}
\toprule
Motif & $p$ & Update for $\rx_{i,t}$ (plus $\epsilon_{i,t}$) & Ranges \\
\midrule
Action memory & $0.25$
& $\delta_i \rx_{i,t-1} + \vw_i^\top b(\ra_{t-1}) + \vv_i^\top \rvm_{t}$
& $\delta_i \in [0.72, 0.97]$ \\
Saturating & $0.25$
& $\rx^{+}_{i,t-1} + r_i b_i\big(1 - g_i \tfrac{\rl_t}{h_i + \rl_t}\big) - r_i \rx^{+}_{i,t-1}$, clipped to $[0,6]$
& $r_i \in [0.02, 0.15]$, $b_i \in [0.5, 1.5]$ \\
& & & $g_i \in [0.25, 0.95]$, $h_i \in [0.3, 2.0]$ \\
Homeostatic & $0.25$
& $\rx_{i,t-1} + \kappa_i(\mu_i - \rx_{i,t-1}) + \vw_i^\top b(\ra_{t-1})$
& $\kappa_i \in [0.03, 0.15]$, $\mu_i \in [-0.5, 0.5]$ \\
Feedback & $0.25$
& $\rho_i \rx_{i,t-1} + \nu_i(\eta_i - \rx_{j(i),t-1}) + \vw_i^\top b(\ra_{t-1})$
& $\rho_i \in [0.65, 0.95]$, $\nu_i \in [0.10, 0.90]$ \\
Readout & $0.20$
& $\varrho_i \rx_{i,t-1} + (1 - \varrho_i)\, \rx_{j(i),t}$
& $\varrho_i \in [0.70, 0.97]$ \\
\bottomrule
\end{tabular}
}
\end{table}

\paragraph{Heterogeneity, statics and the behaviour policy.} Each unit, whether a query or a cohort member, samples a single latent factor $\rvz \sim \mathcal{N}(\vzero, \mI_3)$. This factor influences both the initial state and the policy weights, thereby linking treatment propensity with baseline severity for each individual. The observed static covariates $\rvs \in \R^{5}$ act as a noisy proxy for $\rvz$, comprising one continuous variable, a complementary binary pair, and a two-of-three categorical indicator. To ensure the model does not always rely on baseline features, these statics are active in only 30\% of the tasks and are otherwise set to zero. The dependence of the initial state and policy weights on $\rvz$ is expressed as
\begin{equation}
    \rvx_0 \;\approx\; \mU_{x}\,\rvz + \bm{\epsilon}_0,
    \qquad
    \vw_{u} \;=\; \kappa\,\vw_u^{\text{pop}} + \mU_u \rvz,
    \qquad u \in \{0,1\},
    \label{eq:latent}
\end{equation}
where $\bm{\epsilon}_0 \sim \mathcal{N}(\vzero, 0.1^2\mI)$ and $\vw_u^{\text{pop}} \sim \mathcal{N}(\vzero, \sigma_{\pi}^2\mI)$ with $\sigma_{\pi} \sim \mathcal{U}(0.5, 2.0)$ drawn separately for each bit. The entries of $\mU_x$ and $\mU_u$ are i.i.d.\ $\mathcal{N}(0, \sigma_x^2)$ and $\mathcal{N}(0, \sigma_U^2)$, with $\sigma_x, \sigma_U \sim \mathcal{U}(0.1, 1.0)$ and $\sigma_U$ shared across both bits. The approximation in $\rvx_0$ reflects that coordinates belonging to dynamical motifs are instead initialised near their motif-specific baselines.

Treatment assignments are generated bit by bit using a logistic policy that incorporates the current state, a decaying memory of prior treatments, and the latent factor $\rvz$ via $\vw_u$:
\begin{equation}
    b_{u, t} \sim \mathrm{Bernoulli}\big(\sigma(\vw_u^\top \rvx_t + c_u + \psi_u\, \textnormal{m}_{u, t})\big),
    \qquad
    \textnormal{m}_{u, t} = \lambda_u\, \textnormal{m}_{u, t-1} + b_{u, t-1},
    \label{eq:policy}
\end{equation}
where $\rvm_t = (\textnormal{m}_{0,t}, \textnormal{m}_{1,t})$ is the two-bit treatment memory that also drives the motifs in Table~\ref{tab:motifs}. The task-specific intercept $c_u \sim \mathcal{N}(0,1)$ establishes baseline prevalence. The memory decay $\lambda_u \sim \mathcal{U}(0.5, 0.95)$ and the strictly negative weight $\psi_u \sim \mathcal{U}(-2.0, -0.5)$ ensure that recent treatments reduce the likelihood of subsequent exposure. The applied treatment is constructed as $\ra_t = b_{0, t} + 2 b_{1, t} \in \mathcal{A}$. While this bit-wise approach yields heterogeneous policies, the model only observes the resulting four-level treatment. The policy strength $\kappa$ scales only the population component of the state weights in \eqref{eq:latent}. It equals 0 with probability 0.08, 1 with probability 0.20, and otherwise takes an integer value from $\{2,\dots,5\}$. Because both treatment assignment and the baseline state hinge on $\rvz$, and assignments react to states modified by previous treatments, the generated tasks exhibit varying degrees of time-dependent confounding. The explicit probability mass at $\kappa = 0$ removes the population-level dependence of assignment on the current state, leaving only the weaker unit-specific term $\mU_u\rvz$, and thereby maintains the necessary overlap.

\paragraph{Outcome.} The outcome monitors the state via $R_t$. With probability 0.4, $R_t$ is a single state variate, chosen with preference for coordinates that belong to dynamical motifs. Otherwise, $R_t$ is an unobserved affine projection $\vw_R^\top \rvx_t + b_R$ with $b_R \sim \mathcal{N}(0,1)$, where $\vw_R \sim \mathcal{N}(\vzero, \mI)$ with probability 0.5 and $\vw_R = \vzero$ otherwise. In the latter case the outcome carries no state signal. In one-quarter of the projection tasks, $R_t$ is instead a convex combination $\alpha R^{(1)}_t + (1-\alpha) R^{(2)}_t$ of two such projections, with $\alpha \sim \mathcal{U}(0.35, 0.65)$ and the second projection's weights always drawn from $\mathcal{N}(\vzero, \mI)$. Starting from $\ry_0 = R_0 + \eta_0$, the scalar outcome evolves autoregressively according to
\begin{equation}
    \ry_{t} \;=\; \rho\, \ry_{t-1}
    \;+\; (1-\rho)\big( g\, R_{t} + \vw_a^\top b(\ra_{t-1}) + \vw_c^\top \rvm_{t} + \tau\, t \big)
    \;+\; \eta_{t},
\end{equation}
where $\rvm_t$ is the treatment memory from \eqref{eq:policy}. The coefficients are $\rho \sim \mathcal{U}(0.35, 0.90)$, $g \sim \mathcal{U}(0.35, 1.20)$, $\vw_a \sim \mathcal{N}(\vzero, \sigma_a^2 \mI_2)$ with $\sigma_a = 0.25$ (increased to $0.25\sqrt{2}$ when the task contains a dynamical motif), $\vw_c \sim \mathcal{N}(\vzero, 0.1^2 \mI_2)$, and $\tau \sim \mathcal{N}(0, 0.015^2)$. The noise $\eta_t$ is Gaussian with a scale drawn from $\mathcal{U}(0, 0.06)$ with probability 0.7 and from $\mathcal{U}(0.06, 0.16)$ otherwise.

\subsection{Identifiability}\label{app:identifiability}

\paragraph{Well-defined interventions and consistency.} The treatment is categorical with four levels, and a plan sets those levels directly. Hence, an intervention leaves no ambiguity about what was done. Factual trajectories come from forward simulation of the sampled temporal SCM, and interventionals from replacing the policy with $\bar{\va}$ while reusing the same exogenous draws. The observed trajectory is therefore a potential trajectory at the treatment sequence that was actually applied.

\paragraph{No interference.} Each unit draws its own latent factor $\rvz$, initial state and noise. Mechanism parameters are shared within a task, but no unit's variables enter another unit's equations. Thus, one unit's treatment cannot change another's trajectory.

\paragraph{Sequential ignorability.} By Equation~(\ref{eq:policy}), $\ra_t$ is a function of the current state, the treatment memory, the statics, the unit's policy weights, and an independent coin flip. Given $\mathcal{H}_t$, the trajectory under a plan depends only on the last few (lagged) states, the task's mechanism parameters, the plan itself, and an independent noise draw. Hence, $(\rmX, \rvy)_{t+1:T+H}(\bar{\va}) \perp \ra_t \mid \mathcal{H}_t, \vs$ at every step.

\paragraph{Positivity.} The policy is logistic, so each treatment bit has probability strictly between 0 and 1 and every treatment sequence can occur. The prior also spans a range of overlap, from weakly state-dependent assignment to sharply state-dependent assignment.

\section{Benchmarks}
\label{app:benchmarks}

We use the same four evaluation domains, data-generating code, and evaluation protocol of CausalLongPFN \citep{zare2026causal} as provided in the their repository (\url{https://github.com/Amirhossein-Zare/causal-long-pfn}). Below, we briefly describe each domain.

\paragraph{Common protocol.}
Every domain is cast into the interface of Section~\ref{sec:mtscfm_setup}: at each discrete step $t$ a unit has a time-varying state $\rvx_t$, a scalar outcome $\ry_t$, a treatment $\ra_t \in \mathcal{A} = \{0,1,2,3\}$, and optionally static covariates $\rvs$. Raw trajectories have length $60$, forecasts start only after at least $10$ observed steps, and the horizon is $H=5$. A task is defined by a confounding level $\gamma$ (ten levels), a context size $n \in \{40, 80, 160, 320, 500\}$ and a random seed. In the simulated domains, $\gamma$ scales how strongly the behaviour policy reacts to the current patient state, and hence the strength of time-varying confounding. In MIMIC-III, confounding cannot be varied, so its tasks instead differ in which patients are randomly drawn as context and query. Outcomes are normalized at scoring time using statistics of the context set only.

\paragraph{Interventional and observational queries.}
Cancer, warfarin and HIV are branchable simulators: from a factual patient state we replay the same patient-specific dynamics under alternative treatments, which yields ground-truth interventional targets. One-step queries evaluate all four treatments at the branching point, and horizon-5 queries apply a randomly sampled treatment sequence of length $H$. MIMIC-III contains only observed ICU care, so both one-step and horizon-5 queries are factual predictions under the treatments that were actually administered. MIMIC-III results should therefore be read as temporal prediction results rather than as validation of interventional effects. Table~\ref{tab:benchmark_summary} summarizes the four domains.

\begin{table}[h]
\centering
\small
\caption{Evaluation domains, following \citet{zare2026causal}. The first three provide interventional labels by simulation; MIMIC-III is observational only.}
\label{tab:benchmark_summary}
\vspace{0.2mm}
\resizebox{\linewidth}{!}{
\begin{tabular}{lcllc}
\toprule
Domain & $d_x$ & Treatments ($\ra_t = 0,1,2,3$) & Outcome $\ry_t$ & Labels \\
\midrule
Cancer    & 0  & none, chemo, radio, chemo+radio & $\log(1+\text{clipped tumor volume})$ & interventional \\
Warfarin  & 9 & 0, 2, 5, 10 mg/day              & INR                                  & interventional \\
HIV       & 5  & none, PI, RTI, RTI+PI           & $\log_{10}(1+\text{free virus})$      & interventional \\
MIMIC-III & 9 & none, vaso, vent, vaso+vent     & diastolic blood pressure             & observational \\
\bottomrule
\end{tabular}
}
\end{table}

\subsection{Cancer tumor growth}
This is the non-small-cell lung cancer simulator of \citet{geng2017prediction}, the standard benchmark for longitudinal interventional prediction \citep{lim2018forecasting, bica2020estimating, melnychuk2022causal, li2021g}. Tumor volume grows toward a carrying capacity and is reduced by chemotherapy and radiotherapy, both of which are assigned based on recent tumor size.

\paragraph{Dynamics.}
The treatment $\ra_t \in \{0,1,2,3\}$ splits into a chemotherapy indicator $c_t$ and a radiotherapy indicator $r_t$ via $(c_t, r_t) = b(\ra_t)$. Let $V_t$ denote the raw tumor volume, and let $\operatorname{Vol}(D) = \pi D^3/6$ convert a diameter $D$ into a volume. Chemotherapy builds up a drug concentration that halves every step, $C_t = \tfrac{1}{2} C_{t-1} + 5 c_t$, and radiotherapy gives an immediate dose $R_t = 2 r_t$. For a single patient the volume evolves as
\begin{equation}
    V_{t+1} = V_t \Big( 1 + \rho \log \tfrac{\operatorname{Vol}(30)}{V_t} - \beta_c C_t - \alpha R_t - \beta_r R_t^{2} + \epsilon_t \Big),
    \qquad \epsilon_t \sim \mathcal{N}(0, 10^{-4}),
\end{equation}
where $\operatorname{Vol}(30)$ is the carrying capacity. The logarithmic term is Gompertz growth, the $C_t$ term is the chemotherapy effect, and the two $R_t$ terms are the radiotherapy effect. The growth rate $\rho$, chemosensitivity $\beta_c$,  radiosensitivity $\alpha$ and noise $\epsilon_t$ are specific to each patient, with $\beta_r = \alpha/10$.

\paragraph{Behaviour policy.}
Let $\bar{D}_t$ be the average tumor diameter over the last 15 steps. Chemotherapy and radiotherapy are each given independently with probability
\begin{equation}
    p_t = \sigma\!\Big( \frac{\gamma}{D_{\max}} \Big( \bar{D}_t - \frac{D_{\max}}{2} \Big) \Big),
\end{equation}
where $\sigma$ is the sigmoid function and $D_{\max} = 13$. Larger tumors are therefore treated more often, and $\gamma$ controls how strongly, which induces time-varying confounding.

\paragraph{Outcome.}
The outcome is the log of the tumor volume, clipped at threshold $\operatorname{Vol}(D_{\max})$:
\begin{equation}
    \ry_t = \log\big(1 + \min\{V_t, \operatorname{Vol}(D_{\max})\}\big).
\end{equation}

\paragraph{Queries.}
A query asks for a patient's outcome under one treatment plan at one point in their timeline. Queries are generated by sliding that prediction point forward one step at a time, beginning once $T_{\min} = 10$ steps of history have been observed and ending near the end of the $T_{\max} = 60$ step timeline, which gives $49$ prediction points for one-step queries and $50$ for horizon queries. At each point the simulator supplies the ground truth: under all $n_a = 4$ treatments for a one-step query, and under $2H = 10$ plans drawn at random from $\mathcal{A}^{H}$ for a horizon query, as the $n_a^{H} = 1024$ possible plans are too many to enumerate. A task therefore contributes $n_a \times 49 = 196$ one-step and $2H \times 50 = 500$ horizon-5 queries, fewer when a patient dies or recovers early.

\subsection{Warfarin PK/PD}
\label{app:data_warfarin}
This is a semi-mechanistic simulator of warfarin dosing, built on standard pharmacokinetic/pharmacodynamic (PK/PD) models of the drug \citep{holford1986clinical, international2009estimation, hamberg2010pharmacometric}. Each step covers four hours. The drug is absorbed, cleared, and reaches an effect site, where it slows the production of vitamin-K-dependent clotting factors. The resulting drop in clotting factors raises the INR, which is the outcome.

\paragraph{Treatment.}
The treatment $\ra_t \in \{0,1,2,3\}$ selects a daily dose of $0$, $2$, $5$ or $10$ mg. As in all domains, $\ra_t$ acts on the transition from step $t$ to step $t{+}1$.

\paragraph{Pharmacokinetics.}
The drug passes through three stages: the gut, the plasma, and the effect site. Let $G$ be the amount of drug in the gut, $C_p$ the plasma concentration, and $C_e$ the effect-site concentration. Within each step, they follow
\begin{equation}
    \dot{G} = -k_a G,
    \qquad
    \dot{C}_p = \frac{k_a G}{V_d} - \frac{\mathrm{CL}}{V_d}\, C_p,
    \qquad
    \dot{C}_e = k_{e0}\,(C_p - C_e),
\end{equation}
where $k_a$ is the absorption rate, $V_d$ the volume of distribution, $\mathrm{CL}$ the clearance, and $k_{e0}$ the rate at which the effect site catches up with the plasma. The chosen dose enters the gut stage.

\paragraph{Pharmacodynamics.}
The effect-site concentration inhibits clotting-factor synthesis through a sigmoid $E_{\max}$ curve,
\begin{equation}
    I(t) = E_{\max}\, \frac{C_e(t)^{\lambda}}{C_e(t)^{\lambda} + \mathrm{EC}_{50}^{\lambda}},
\end{equation}
with Hill coefficient $\lambda$. Each clotting factor $F \in \{\mathrm{II}, \mathrm{VII}, \mathrm{X}, \mathrm{PC}\}$ is produced at a rate set by the vitamin-K level $\mathrm{VK}$ and reduced by the inhibition, and it is removed at its own turnover rate $k_F$:
\begin{equation}
    \dot{F}(t) = k_F \big( \mathrm{VK}(t) \cdot (1 - s_F I(t)) - F(t) \big),
\end{equation}
where $s_F$ is the factor's sensitivity to the drug. Because factors turn over slowly, the anticoagulant effect lags the dose.

\paragraph{INR.}
The INR is read out from how far the factors fall below their normal level of $1$.
\begin{equation}
    \Delta(t) = 1.30\,[1 - F^{\mathrm{VII}}(t)]_+ + 0.95\,[1 - F^{\mathrm{X}}(t)]_+ + 0.80\,[1 - F^{\mathrm{II}}(t)]_+ .
\end{equation}
The deficit is mapped to a prothrombin-time ratio and then to the INR:
\begin{equation}
    \mathrm{PT}(t) = 1 + 1.6\,\Delta(t) + 0.70\,\Delta(t)^{2},
    \qquad
    \mathrm{INR}(t) = \mathrm{INR}_0 \, \mathrm{PT}(t)^{\,\mathrm{ISI}},
\end{equation}
where $\mathrm{INR}_0$ is the baseline INR and $\mathrm{ISI}$ is the sensitivity index of the assay.

\paragraph{Patient heterogeneity.}
Patients differ in CYP2C9 metabolism class, VKORC1 sensitivity, age, clearance, absorption, effect-site kinetics, drug sensitivity, baseline vitamin K, adherence, and the dose they need for maintenance. A clinic-level bias further shifts dosing decisions.

\paragraph{Behaviour policy.}
The dose is drawn from a softmax over the four dose levels. Its logits depend mainly on the current INR, its distance from the therapeutic range, and its trend. They also depend on the effect-site concentration, recent dose load, adherence, age, maintenance-dose class, and clinic bias. The confounding level $\gamma$ scales the INR-dependent terms, so a larger $\gamma$ ties dosing more closely to the patient's current state and strengthens time-varying confounding.

\paragraph{State and outcome.}
The outcome is $\ry_t = \mathrm{INR}_t$. The model also sees $d_x = 9$ covariates: concentration, effect-site concentration, factors II and VII, vitamin K, the dose load over the past seven days, CYP class, VKORC1 class, and normalized age.

\paragraph{Queries.}
A query asks for a patient's outcome under one treatment plan at one point in their timeline. The prediction point slides forward one step at a time, starting once $T_{\min} = 10$ steps have been observed. At each point the simulator is rerun under all $n_a = 4$ doses for a one-step query and under $2H = 10$ plans drawn at random from $\mathcal{A}^{H}$ for a horizon query. A horizon query must fit entirely inside the $T_{\max} = 60$ step timeline, so its prediction point stops $H$ steps before the end. This leaves $49$ one-step and $45$ horizon points, and a task contributes $n_a \times 49 = 196$ one-step and $2H \times 45 = 450$ horizon-5 queries.

\subsection{HIV}
\label{app:data_hiv}
This domain uses the HIV treatment ODE of \citet{adams2004dynamic}, as implemented in the WhyNot suite \citep{miller2020whynot}. It describes how the immune system and the virus change over time during antiretroviral treatment, and interventional targets come from altering the treatments a patient receives in the future.

\paragraph{Treatment.}
Each regimen is defined by two efficacies, $\epsilon_1$ for RTI and $\epsilon_2$ for PI. Treatment $\ra_t = 0$ gives neither drug, $(\epsilon_1, \epsilon_2) = (0,0)$; $\ra_t = 1$ gives PI alone, $(0, 0.3)$; $\ra_t = 2$ gives RTI alone, $(0.7, 0)$; and $\ra_t = 3$ combines both, $(0.7, 0.3)$.

\paragraph{Dynamics.}
Six quantities make up the state: the free virus $V$, the immune response $E$, and two kinds of target cells, each split into a healthy population ($P_1$, $P_2$) and an infected one ($P_1^*$, $P_2^*$). Their evolution is
\begin{align}
    \dot{P}_1 &= \lambda_1 - d_1 P_1 - (1-\epsilon_1)\, k_1 V P_1, \\
    \dot{P}_1^* &= (1-\epsilon_1)\, k_1 V P_1 - \delta P_1^* - \eta_1 E P_1^*, \\
    \dot{P}_2 &= \lambda_2 - d_2 P_2 - (1-f\epsilon_1)\, k_2 V P_2, \\
    \dot{P}_2^* &= (1-f\epsilon_1)\, k_2 V P_2 - \delta P_2^* - \eta_2 E P_2^*, \\
    \dot{V} &= (1-\epsilon_2)\, N \delta\, (P_1^* + P_2^*) - c V
    - \big[ (1-\epsilon_1)\, \rho_1 k_1 P_1 + (1-f\epsilon_1)\, \rho_2 k_2 P_2 \big] V, \\
    \dot{E} &= \lambda_E
    + \frac{b_E\, (P_1^* + P_2^*)}{P_1^* + P_2^* + \kappa_b}\, E
    - \frac{d_E\, (P_1^* + P_2^*)}{P_1^* + P_2^* + \kappa_d}\, E
    - \delta_E E .
\end{align}

\paragraph{Patient heterogeneity.}
Variation across patients comes from four sources: random perturbations of the ODE parameters, a per-patient scaling of each drug's efficacy, individual thresholds on viral load and immune response, and a patient-specific degree of treatment aggressiveness.

\paragraph{Behaviour policy.}
At each step, a severity score is formed from the current virus and immune levels, each transformed as $\log_{10}(1+\cdot)$. This score is multiplied by $\gamma$ and combined with a term that favours staying on the previous treatment, and a softmax over the four categories gives the probability of the next one. The higher $\gamma$ is, the more the choice of regimen reflects the patient's biological state.

\paragraph{State and outcome.}
The model observes each of the six quantities after a $\log_{10}(1+\cdot)$ transform. Free virus on this scale, $\ry_t = \log_{10}(1 + V_t)$, is the outcome, and the other five quantities form the covariates ($d_x = 5$).

\paragraph{Queries.}
A query asks for a patient's outcome under one treatment plan at one point in their timeline. The prediction point slides forward one step at a time, starting once $T_{\min} = 10$ steps have been observed and running through the $T_{\max} = 60$ step timeline. This gives $49$ one-step and $50$ horizon points. At each point, the simulator is rerun under all $n_a = 4$ regimens for a one-step query and under $2H = 10$ plans drawn at random from $\mathcal{A}^{H}$ for a horizon query. A task therefore contributes $n_a \times 49 = 196$ one-step and $2H \times 50 = 500$ horizon-5 queries.

\subsection{MIMIC-III}\label{app:mimic}
This benchmark is built from hourly ICU stays in MIMIC-III \citep{PhysioNet-mimiciii-1.4, pollard_physionet_2026} using a MIMIC-Extract-style pipeline \citep{wang2020mimic}, with each stay treated as one sequence. The 10-dimensional state consists of diastolic and mean blood pressure, oxygen saturation, heart rate, respiratory rate, Glasgow Coma Scale total, glucose, creatinine, bicarbonate and sodium. Static covariates $\rvs$ are derived from demographics. Treatment combines vasopressor use and mechanical ventilation as $\ra_t = \mathbb{I}\{\text{vaso}_t\} + 2\,\mathbb{I}\{\text{vent}_t\}$. The outcome is diastolic blood pressure. Because interventional outcomes are unobservable, all MIMIC-III queries are factual.

\paragraph{Queries.} Queries are generated by sliding the prediction point forward as in the simulated domains, from $T_{\min} = 10$ to near the end of the record. The difference is that there is no simulator: the only outcome ever observed is the one that followed the treatment actually given, so nothing can be re-run under an alternative treatment or plan and each point yields one factual query rather than $n_a$ or $2H$ of them. A task therefore contributes at most $49$ one-step and $50$ horizon-5 queries. Prediction points whose outcome was not recorded are dropped.

\section{Baselines}
\label{app:baselines}

This appendix describes the comparison methods. We retrain every comparison method from scratch under a common protocol, using the same hyperparameters, data splits and simulation settings as \citet{zare2026causal} so that our results are directly comparable to theirs. The one exception is GT \citep{hess2024g}; its outcome-prediction numbers in Table~\ref{tab:main_results} are taken from \citet{zare2026causal}. All other numbers in the table, for both outcome prediction and covariate forecasting, come from our own runs, including those for CLPFN. The six dataset-specific estimators cover the main ways of handling time-varying confounding: inverse-probability weighting (MSM, RMSN) \citep{robins2000marginal, lim2018forecasting}, neural $g$-computation (G-Net, GT) \citep{li2021g, hess2024g}, and adversarially balanced representations (CRN, CT) \citep{bica2020estimating, melnychuk2022causal}. Table~\ref{tab:baseline_summary} gives an overview.

\begin{table}[t]
\centering
\small
\caption{Overview of the comparison methods.}
\label{tab:baseline_summary}
\vspace{0.2mm}
\resizebox{\linewidth}{!}{
\begin{tabular}{lllll}
\toprule
Method & Backbone & Confounding adjustment & Training objective & Covariate forecasts \\
\midrule
MSM   & Linear / ridge regression   & Inverse-propensity weights (logistic) & Weighted per-horizon regression & -- \\
RMSN  & LSTM encoder--decoder       & Inverse-propensity weights (RNN)      & Weighted MSE                    & -- \\
G-Net & LSTM                        & $g$-computation                       & Outcome + covariate MSE         & native \\
CRN   & LSTM encoder--decoder       & Adversarial balancing                 & Outcome MSE + treatment CE      & -- \\
CT    & Multi-stream transformer    & Adversarial balancing                 & Outcome MSE + treatment CE      & -- \\
GT    & Multi-stream transformer    & $g$-computation                       & Outcome MSE                     & -- \\
CLPFN & pre-trained transformer (PFN) & Learned from the prior                & Synthetic NLL                   & one target per run \\
\bottomrule
\end{tabular}
}
\end{table}

All methods use the timing convention of Section~\ref{sec:mtscfm_setup}. The history is available up to and including step $T$. The first planned treatment $\bar{a}_T$ produces the state at $T{+}1$. The forecast for step $T{+}h$ may use only $\bar{a}_T, \dots, \bar{a}_{T+h-1}$.

\paragraph{Scaling and scoring.}
Continuous inputs of the baselines are standardized with statistics of the context trajectories in the corresponding benchmark file. Scores are reported as RMSE on a common scale that is likewise computed from the context set only. The PFNs normalize internally with their own context statistics. Their predictions are therefore first mapped back to raw units and then onto the common scale, so that all methods are scored identically.

\paragraph{Model selection.}
The six estimators are tuned with context data only. The search grid is given in Table~\ref{tab:baseline_hparam_search_spaces}. In all cases the selected configuration is retrained on the full context set before any query is scored, and query labels never influence the selection. The two PFNs receive no such treatment: both are used as frozen pre-trained networks, with no parameter updates, no validation split and no hyperparameter choices on the target domain. For the CLPFN, we use the released checkpoint (\url{https://huggingface.co/Amirhossein-Zare/causal-long-pfn}).

\begin{table}[t]
\centering
\scriptsize
\setlength{\tabcolsep}{3pt}
\caption{Search grids for the dataset-specific baselines, following \citet{zare2026causal}. Candidates are sampled at random from the listed values and ranked on a held-out split of the context set. The PFNs are absent because they are not tuned on the target domain.}
\label{tab:baseline_hparam_search_spaces}
\vspace{0.2mm}
\begin{tabular}{p{0.11\linewidth} p{0.42\linewidth} p{0.39\linewidth}}
\toprule
Method & Model capacity & Training and regularization \\
\midrule
MSM &
Outcome regressor: linear or ridge ($\alpha \in \{0.1, 1, 10\}$); history of 2 lags. &
Logistic propensities ($C = 10^6$, at most 500 iterations); stabilized weights clipped to the $1\%$ and $99\%$ quantiles of the context set. \\
\midrule
RMSN &
1 or 2 recurrent layers. Encoder and decoder widths come from a grid that scales with the input size: $C_{\text{hist}} = d_x + 8$ and $C_{\text{dec}} = 8$ are multiplied by $\{0.5, 1, 2, 4\}$, rounded to multiples of 16, clipped to $[32, 160]$, and merged with $\{32, 48, 64, 96, 128\}$. &
Dropout $\{0.1, \dots, 0.5\}$; learning rates of the propensity, encoder and decoder networks each in $\{10^{-2}, 10^{-3}, 10^{-4}\}$; encoder batch $\{64, 128, 256\}$; decoder batch $\{256, 512, 1024\}$; gradient clip $\{0.5, 1, 2, 4\}$. \\
\midrule
G-Net &
Hidden width $\{48, 64, 96, 128\}$; representation width $\{48, 64, 96\}$; 1 or 2 recurrent layers. &
Dropout $\{0.05, 0.1, 0.2\}$; learning rate $\{10^{-3}, 3{\times}10^{-4}\}$; batch $\{32, 64\}$; epochs $\{80, 120\}$; covariate loss weight $\lambda_x \in \{0.15, 0.25, 0.35\}$. \\
\midrule
CRN &
1 or 2 recurrent layers. Hidden, balanced and fully connected widths come from an input-scaled grid built from $C_{\text{hist}} = d_x + 10$ and $C_{\text{dec}} = 10$, as for RMSN. It is merged with $\{32, 48, 64, 96, 128\}$ for the hidden and balanced widths and with $\{32, 64, 96, 128, 192\}$ for the fully connected width. &
Dropout $\{0.1, \dots, 0.5\}$; encoder and decoder learning rates each in $\{10^{-2}, 10^{-3}, 10^{-4}\}$; encoder batch $\{64, 128, 256\}$; decoder batch $\{256, 512, 1024\}$; gradient clip $\{0.5, 1, 2\}$. \\
\midrule
CT &
Layers $\{2, 3, 4\}$; heads $\{2, 4\}$; sequence, balanced and fully connected widths each in $\{64, 96, 128\}$. &
Dropout $\{0.05, 0.1, 0.2\}$; learning rate $\{10^{-3}, 3{\times}10^{-4}, 10^{-4}\}$; weight decay $\{10^{-5}, 10^{-4}, 10^{-3}\}$; batch $\{32, 64\}$; gradient clip $\{0.5, 1\}$; treatment loss weight $\{0.05, 0.1, 0.2\}$. \\
\midrule
GT &
Layers $\{2, 3, 4\}$; heads $\{2, 4\}$; model and balanced widths each in $\{32, 48, 64, 96, 128\}$; fully connected width $\{32, 64, 96, 128, 192\}$. &
Dropout $\{0.1, 0.2, 0.3\}$; learning rate $\{10^{-3}, 10^{-4}, 10^{-5}\}$; weight decay $\{10^{-5}, 10^{-4}, 10^{-3}\}$; batch $\{16, 32, 64\}$. \\
\bottomrule
\end{tabular}
\end{table}

\subsection{Covariate forecasting}
\label{app:baseline_covariates}
Only two comparison methods can be scored on covariates. G-Net produces covariate forecasts as part of its standard rollout, and we evaluate those forecasts directly. CLPFN has a single target column, so we query it once per covariate, labelling covariate $j$ as the target variable and the original outcome as one of the remaining variates. This relabelling is not a departure from the evaluation protocol: in these domains every time-varying variable is endogenous, driven by the past of the other variables and by the assigned treatments. CLPFN therefore still conditions on the full system, and a domain requires $d_x$ separate forward passes per query. \modelabb, by contrast, predicts all $d_x$ covariates and the outcome in one pass. For all three models, covariate errors are computed per variable on the context-normalized scale.

\section{Additional Results}
\label{app:additional_results}
This appendix breaks the aggregate covariate results of Table~\ref{tab:covar_results} down by variable, and reports the distributional metrics referenced in Section~\ref{sec:results}. Tables~\ref{tab:covar_hiv}--\ref{tab:covar_warfarin} give per-covariate RMSE on HIV, MIMIC-III and Warfarin for \modelabb, CLPFN and G-Net; the best value in each row is in bold. 

\begin{table}[t]
\centering
\scriptsize
\setlength{\tabcolsep}{2.8pt}
\newcommand{\ms}[2]{#1{\scriptsize$\pm$#2}}
\caption{Per-covariate prediction results on HIV. Normalized RMSE, lower is better.}
\label{tab:covar_hiv}
\vspace{0.2mm}
\resizebox{\linewidth}{!}{
\begin{tabular}{lcccccc}
\toprule
& \multicolumn{2}{c}{\modelabb\,} & \multicolumn{2}{c}{CLPFN} & \multicolumn{2}{c}{G-Net} \\
\cmidrule(lr){2-3} \cmidrule(lr){4-5} \cmidrule(lr){6-7}
Covariate & One-step & Horizon-5 & One-step & Horizon-5 & One-step & Horizon-5 \\
\midrule
$P_1$ & \textbf{\ms{0.040}{0.070}} & \textbf{\ms{0.208}{0.317}} & \ms{0.100}{0.351} & \ms{0.299}{0.610} & \ms{0.123}{0.253} & \ms{0.293}{0.360} \\
$P_1^*$ & \textbf{\ms{0.060}{0.036}} & \ms{0.220}{0.125} & \ms{0.064}{0.040} & \ms{0.283}{0.154} & \ms{0.098}{0.052} & \textbf{\ms{0.219}{0.147}} \\
$P_2$ & \textbf{\ms{0.036}{0.024}} & \textbf{\ms{0.212}{0.167}} & \ms{0.049}{0.032} & \ms{0.301}{0.208} & \ms{0.102}{0.071} & \ms{0.222}{0.147} \\
$P_2^*$ & \textbf{\ms{0.026}{0.013}} & \textbf{\ms{0.136}{0.085}} & \ms{0.039}{0.017} & \ms{0.234}{0.137} & \ms{0.094}{0.058} & \ms{0.226}{0.127} \\
$E$ & \textbf{\ms{0.004}{0.003}} & \textbf{\ms{0.023}{0.016}} & \ms{0.016}{0.044} & \ms{0.090}{0.078} & \ms{0.066}{0.074} & \ms{0.158}{0.109} \\
\bottomrule
\end{tabular}
}
\end{table}

\begin{table}[t]
\centering
\scriptsize
\setlength{\tabcolsep}{2.8pt}
\newcommand{\ms}[2]{#1{\scriptsize$\pm$#2}}
\caption{Per-covariate prediction results on MIMIC-III. Normalized RMSE, lower is better.}
\label{tab:covar_mimic}
\vspace{0.2mm}
\resizebox{\linewidth}{!}{
\begin{tabular}{lcccccc}
\toprule
& \multicolumn{2}{c}{\modelabb\,} & \multicolumn{2}{c}{CLPFN} & \multicolumn{2}{c}{G-Net} \\
\cmidrule(lr){2-3} \cmidrule(lr){4-5} \cmidrule(lr){6-7}
Covariate & One-step & Horizon-5 & One-step & Horizon-5 & One-step & Horizon-5 \\
\midrule
Mean blood pressure & \ms{0.625}{0.199} & \textbf{\ms{0.682}{0.246}} & \ms{0.628}{0.273} & \ms{0.685}{0.234} & \textbf{\ms{0.624}{0.191}} & \ms{0.726}{0.262} \\
Oxygen saturation & \ms{0.553}{0.225} & \textbf{\ms{0.560}{0.265}} & \textbf{\ms{0.549}{0.289}} & \ms{0.575}{0.298} & \ms{0.553}{0.205} & \ms{0.575}{0.264} \\
Heart rate & \ms{0.423}{0.175} & \ms{0.527}{0.230} & \textbf{\ms{0.364}{0.143}} & \textbf{\ms{0.517}{0.229}} & \ms{0.441}{0.183} & \ms{0.580}{0.239} \\
Respiratory rate & \ms{0.668}{0.233} & \textbf{\ms{0.717}{0.227}} & \textbf{\ms{0.667}{0.229}} & \ms{0.718}{0.216} & \ms{0.680}{0.232} & \ms{0.769}{0.244} \\
Glasgow coma scale & \ms{0.170}{0.238} & \textbf{\ms{0.255}{0.289}} & \textbf{\ms{0.139}{0.198}} & \ms{0.274}{0.325} & \ms{0.235}{0.224} & \ms{0.351}{0.253} \\
Glucose & \ms{0.396}{0.240} & \textbf{\ms{0.545}{0.315}} & \textbf{\ms{0.318}{0.243}} & \ms{0.578}{0.420} & \ms{0.391}{0.252} & \ms{0.581}{0.310} \\
Creatinine & \textbf{\ms{0.054}{0.066}} & \textbf{\ms{0.088}{0.090}} & \ms{0.135}{0.518} & \ms{0.129}{0.295} & \ms{0.185}{0.205} & \ms{0.201}{0.190} \\
Bicarbonate & \ms{0.183}{0.089} & \ms{0.315}{0.149} & \textbf{\ms{0.150}{0.104}} & \textbf{\ms{0.303}{0.146}} & \ms{0.274}{0.253} & \ms{0.379}{0.174} \\
Sodium & \ms{0.180}{0.104} & \ms{0.325}{0.166} & \textbf{\ms{0.172}{0.281}} & \textbf{\ms{0.310}{0.167}} & \ms{0.251}{0.205} & \ms{0.393}{0.200} \\
\bottomrule
\end{tabular}
}
\end{table}

\begin{table}[t]
\centering
\scriptsize
\setlength{\tabcolsep}{2.8pt}
\newcommand{\ms}[2]{#1{\scriptsize$\pm$#2}}
\caption{Per-covariate prediction results on Warfarin. Normalized RMSE, lower is better.}
\label{tab:covar_warfarin}
\vspace{0.2mm}
\resizebox{\linewidth}{!}{
\begin{tabular}{lcccccc}
\toprule
& \multicolumn{2}{c}{\modelabb\,} & \multicolumn{2}{c}{CLPFN} & \multicolumn{2}{c}{G-Net} \\
\cmidrule(lr){2-3} \cmidrule(lr){4-5} \cmidrule(lr){6-7}
Covariate & One-step & Horizon-5 & One-step & Horizon-5 & One-step & Horizon-5 \\
\midrule
Concentration & \textbf{\ms{0.006}{0.020}} & \textbf{\ms{0.018}{0.066}} & \ms{0.008}{0.047} & \ms{0.025}{0.090} & \ms{0.045}{0.122} & \ms{0.082}{0.198} \\
Effect site & \textbf{\ms{0.003}{0.004}} & \textbf{\ms{0.008}{0.026}} & \ms{0.006}{0.046} & \ms{0.021}{0.088} & \ms{0.043}{0.116} & \ms{0.074}{0.186} \\
Factor II & \textbf{\ms{0.016}{0.004}} & \textbf{\ms{0.077}{0.018}} & \ms{0.020}{0.007} & \ms{0.111}{0.033} & \ms{0.119}{0.105} & \ms{0.208}{0.158} \\
Factor VII & \ms{0.056}{0.013} & \textbf{\ms{0.251}{0.064}} & \textbf{\ms{0.045}{0.011}} & \ms{0.262}{0.067} & \ms{0.095}{0.074} & \ms{0.309}{0.135} \\
Vitamin K & \ms{0.108}{0.024} & \ms{0.367}{0.094} & \textbf{\ms{0.066}{0.015}} & \textbf{\ms{0.352}{0.091}} & \ms{0.162}{0.093} & \ms{0.422}{0.127} \\
7-day dose load & \ms{0.051}{0.009} & \textbf{\ms{0.123}{0.023}} & \textbf{\ms{0.033}{0.005}} & \ms{0.126}{0.022} & \ms{0.095}{0.073} & \ms{0.212}{0.114} \\
CYP2C9 & \textbf{\ms{0.003}{0.001}} & \textbf{\ms{0.006}{0.010}} & \ms{0.006}{0.006} & \ms{0.035}{0.041} & \ms{0.079}{0.079} & \ms{0.152}{0.140} \\
VKORC1 & \textbf{\ms{0.003}{0.001}} & \textbf{\ms{0.005}{0.004}} & \ms{0.009}{0.006} & \ms{0.041}{0.028} & \ms{0.086}{0.123} & \ms{0.140}{0.117} \\
Age & \textbf{\ms{0.003}{0.001}} & \textbf{\ms{0.007}{0.005}} & \ms{0.009}{0.007} & \ms{0.047}{0.039} & \ms{0.072}{0.081} & \ms{0.128}{0.117} \\
\bottomrule
\end{tabular}
}
\end{table}

\end{document}